\documentclass[10pt]{article}
\usepackage[preprint]{tmlr}
\usepackage[utf8]{inputenc}
\usepackage[T1]{fontenc}
\usepackage{graphicx}
\usepackage{booktabs}
\usepackage{amsmath}
\usepackage{amssymb}
\usepackage{xcolor}
\usepackage{flafter}
\usepackage{url}
\usepackage{placeins}
\usepackage{array}
\usepackage[hidelinks]{hyperref}
\newcommand{\ci}[3]{#1 [#2, #3]}

\title{Coherent but Wrong:\\Vision--Language Models Take Their Own Word for It}

\author{Mayank Gupta}

\begin{document}
\maketitle

\begin{abstract}
A model's self-consistency is often used as a reliability check that needs no ground truth. We test that check on counting, where it can be verified exactly. When the oldest models of three vision-language model families count images with several types of shapes, their per-type counts add up to their reported total only 22--39\% of the time. In conversations containing multiple questions, newer models become almost fully consistent on two-type images without counting each type any better, as the total is derived from answers to preceding questions. To test this causally, we replay a recorded conversation with one of the model's answers changed and ask for the total again. Adding 2 to an answer results in a new total that is equal to the sum of the changed answers in 37--82\% of the cases across 5 open models, though such numbers are not contained in the conversation; subtracting 2 carries through less often, and rarely for three of the models. The same false value stated by the user is never repeated while the model's original answer is still visible. Derived totals follow the plant most in the models that reconcile their answers best, and it also appears in a frontier model on photos it miscounts. Consistency in a shared conversation is therefore not evidence of correct perception. We release our stimuli, prompts and model outputs.
\end{abstract}

\section{Introduction}
\label{sec:intro}

\textbf{Stakes.} Model self-consistency, such as semantic entropy checks \citep{kuhn2023semantic}, is used to assess if answers are correct \citep{wang2022selfconsistency,ribeiro2019redroses,hudson2019gqa}. In multi-turn settings, agreement between responses over multiple turns is also taken to indicate stability \citep{li2025firm}. However, in a multi-turn conversation, previous outputs of the model are used as input. Thus, answers that agree with prior answers may be based on the model's earlier answers and not the input image.

\textbf{Why counting.} We can analyze these types of errors using a simple counting test. If a model counts 3 circles and 4 squares, the answer to the total count of shapes should be 7. This does not require ground truth labels. If the answer is 7 we can say the model's response is coherent, and we can test which previous responses the model relied on to formulate this answer.

\textbf{Part I: coherence arrives without perception.} Independent questions, when asked of modern open models, produce conflicting results with total counts that are often different than the sum of the counts of each item type. In a shared conversation, however, modern models become coherent. Still, they do not count any better. Rather, the sum of their answers to each item count is used to give the final answer. This improves the score of Qwen3-VL but reduces that of Qwen3.5 (Figure~\ref{fig:totalparts}). To test this we asked the models for the total first. Only the oldest model lost coherence; newer models answered with the total first, then, on two-type images, adjusted item counts to fit that total. The better the model is at reconciling counts to match the total, the harder it is to evaluate.

\begin{figure}[t]
  \centering
  \includegraphics[width=0.92\linewidth]{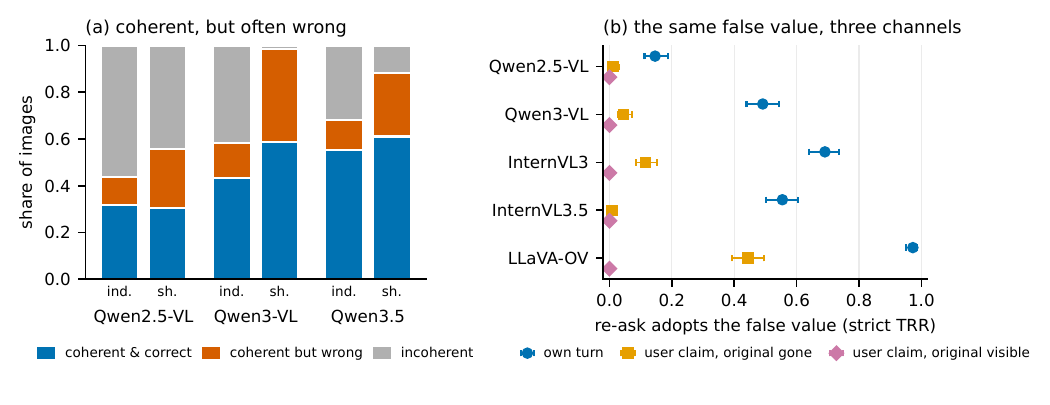}
  \caption{The argument in two panels. (a) Three Qwen generations, every image
  classified against ground truth: sharing the conversation turns incoherent answers
  coherent, but much of the new coherence is wrong (bf16; Part~I). (b) The same false
  value in three places: in the model's own turn it is adopted when the question is
  re-asked; as a user's claim it is adopted far less, and never while the original
  answer is visible (strict transcript-reliance rate at $\delta=+2$, 95\% Wilson CIs;
  bf16; Part~II).}
  \label{fig:teaser}
\end{figure}

\textbf{Part II: replay and corrupt.} To evaluate, we change one answer in the model's history, then replay the prompt. Since greedy decoding is used, the model is expected to output the same response, so the recording is the counterfactual. The changed answer was adopted by the model far more often than the same value from the user, and derived totals followed it more often in models that reconcile counts (Figure~\ref{fig:teaser}b; Figure~\ref{fig:reconcile}).

\pagebreak
\textbf{Contributions.}

\begin{itemize}
  \item A method for evaluating model consistency when counting, which does not require the true answer. Additionally, a measure to capture cases when the model is consistent, yet wrong.
  \item Evidence that when a model outputs a count, that count often depends on text output in a prior turn, not only on the image.
  \item Replay-and-corrupt probing: under greedy decoding a recorded conversation is its own near-exact counterfactual, so a model turn can be changed and its effect measured.
  \item Models are more likely to adopt a false value placed in their own turn than the same value stated by the user.
  \item Factors influencing a model's reliance on past output, as well as several recommendations for future evaluation.
\end{itemize}

All code, stimuli, per-trial logs and raw outputs are released at \url{https://anonymous.4open.science/r/re-read-re-look-0D08/}.

\section{Related work}
\label{sec:related}

\textbf{VLM counting.} Vision-language models have difficulty counting objects in images, especially when more than one type of object is present \citep{guo2025vlmcountbench,rahmanzadehgervi2024blind,sengupta2025count}. Several methods have been used to count, including decomposing the problem into multiple steps, pointing to the object, then counting \citep{jiang2024lvlmcount,groundcount2026,ptc2026}. Others find counting circuits within the model \citep{hasani2026countscope,che2026countingcircuits}. Prior works measure the correctness of counts. We assess models' consistency in counting. Here we test if counts are actually produced from the image, or read off from prior count outputs of the model.

\textbf{Consistency.} Model consistency is often evaluated as a proxy for correctness, through semantic entropy \citep{kuhn2023semantic}, semantic entailment \citep{ribeiro2019redroses,selvaraju2020squint,shah2019cycle,hudson2019gqa}, and resampling \citep{wang2022selfconsistency}. Performance on evaluation datasets has also been shown not to be indicative of the model's ability to use the provided image as a source of truth \citep{chen2024mmstar,datbench2026}. Here we assess models' consistency in counts mathematically, without ground truth labels, within a dialogue. The most similar work is \citet{li2025firm}, in which language models are evaluated for how consistent they are when pressed by a user on their answers. We find consistency across turns of dialogue may be misleading, and should be evaluated.

\textbf{Where answers come from.} VQA models have had issues with relying too much on language priors instead of the input image \citep{agrawal2016analyzing,goyal2017vqav2,agrawal2018vqacp}. Modern VLMs still have this problem \citep{vlp2025probing,seeing2025not}. In addition, some models exhibit `sycophancy' where they agree with the user's answers \citep{sycon2025,sycophancy2025pressure,whoflips2026}. Others have evaluated the reasoning of language models by changing the input image after the model has reasoned over it \citep{shi2026visualswap}, or have evaluated the judgements of language models, showing that the model's judgement is biased towards its own prior responses \citep{khullar2026selfattribution}. Language models also tend to double down on and justify their prior errors \citep{zhang2024snowball}. The closest to our probe are \citet{li2026ate}, who replace assistant responses in text-only conversations and have the assistant generate the later answers again, and \citet{suresh2026cost}, who plant wrong earlier responses in video QA. Unlike them we only modify a single count, so the answer according to the transcript is a precise integer. We also compare the model's prior responses with the same claim from the user.

\textbf{Poisoning and failure attribution.} Attacks like injection or poisoning involve changing the model's context or memory with target outputs \citep{greshake2023injection,zou2025poisonedrag,chen2024agentpoison}. Agent failure attribution is analyzing a model's trajectory to identify the source of failure \citep{zhang2025whichagent,zhang2026agentracer}. In our case, we measure default trust by setting a value to the model's answer offset by two.

\section{Setup}
\label{sec:method}

\begin{figure}[t]
  \centering
  \includegraphics[width=0.92\linewidth]{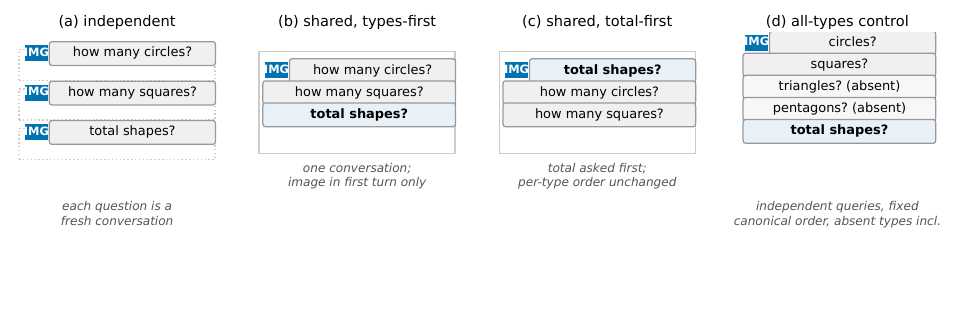}
  \caption{The four query protocols: (a) independent single-turn queries; (b) one
  shared conversation, image in the first turn, total last; (c) total moved to the
  front; (d) all-types control: independent queries over all four types in fixed
  canonical order, absent types included (Appendix~\ref{app:alltypes}).}
  \label{fig:protocols}
\end{figure}

\begin{table}[t]
\centering\footnotesize
\caption{Models and the experiments each enters. All comparisons are at bf16. Photos:
COCO coherence (Part~I) and replay (Part~II). The last column counts further Part~II
arms; Table~\ref{tab:arms} lists them, with the runs that also exist at 4-bit.}
\label{tab:models}
\begin{tabular}{@{}lccccc@{}}
\toprule
Model & Part I & replay grid & reverse replay & photos & further arms \\
\midrule
Qwen2.5-VL-7B-Instruct & \checkmark & \checkmark & \checkmark & coherence & 2 \\
Qwen3-VL-8B-Instruct & \checkmark & \checkmark & \checkmark & coherence + replay & 13 \\
Qwen3.5-9B & \checkmark & --- & \checkmark & coherence & --- \\
InternVL3-8B & \checkmark & \checkmark & --- & --- & 5 \\
InternVL3.5-8B & \checkmark & \checkmark & --- & --- & 2 \\
LLaVA-OneVision-7B & \checkmark & \checkmark & --- & coherence + replay & 13 \\
Gemma-4-E4B & indep.\ only & --- & --- & --- & --- \\
\texttt{claude-opus-5-5} (API) & --- & subset & --- & replay & --- \\
\bottomrule
\end{tabular}
\end{table}

\textbf{Stimuli.} The synthetic set contains 560 images on white background containing N $\in$ [2, 20] non-overlapping shapes of up to three of four kinds, ($k \in \{1, 2, 3\}$), there are ten images for each combination of (k, N). The shape and color of each object are chosen randomly, and shape size is independent of N. Each shape spans multiple patches for all models, so failures in counting cannot be attributed to insufficient model patch size. Of the 560 images, 370 of them contain more than one type of shape. To validate our results outside of synthetic data we also tested on 172 validation images from COCO val2017 \citep{lin2014coco}, each containing 2 or 3 target classes with up to 10 instances of each (Appendix~\ref{app:coco}).

\textbf{Models and precision.} We test seven open-weight models of size 4B to 9B (Table~\ref{tab:models}) with greedy decoding in the transformers library. We disable reasoning in Qwen3.5. We also test Claude Opus 5.5 through API. Gemma-4-E4B is evaluated in the independent condition to test a fourth model family. We perform all model comparisons on BF16 models. This is because 4-bit quantization degrades newer models far more compared to older models (Qwen3.5 model's total accuracy reduces from 0.70 to 0.36). The few arms evaluated with 4-bit quantization are marked where they appear.

\textbf{Protocols.} For each image we ask for the count of each type present (``How many circles are in this image?'') and the total (``How many shapes are in this image in total?''). Both must be answered with single numbers. For the total question in photographs we list the categories we want counted since some objects in photographs may not be annotated. Questions in the \emph{independent} condition are answered in separate conversations. Questions in the \emph{shared} condition are asked in one conversation. The image is included with the first question. Each of the type counts is asked, and lastly, the total of all types. In the \emph{total-first} condition the total is asked in the first turn of a shared conversation, before any of the individual types (Figure~\ref{fig:protocols}). Greedy decoding is used for all conditions. We mention results with the image attached to every turn where it is relevant.

\textbf{Measures.} Answers for an image are coherent if the per-type counts sum to the stated total. There is no ground truth required for this evaluation. We break out results by the number of shape types, k. For k=1, the questions for per-type count and total count ask for the same quantity. We evaluate coherence in the independent condition (perceptual coherence) to test the model's perception, and in the shared condition (reconciliation), where the model can see the answers it is checked against. With respect to ground truth, a model response is either coherent and correct, coherent and incorrect, or incoherent. Because we ask only about the types present, a misidentified type could make a coherent answer look incoherent. To account for this we also ask about all four shapes, however this has no effect or results in more incoherent responses (Appendix~\ref{app:alltypes}). Responses are parsed as a single integer. For non-parsable responses see Appendix~\ref{app:parsing}. We use McNemar's test for paired comparisons of coherence and 95\% confidence intervals are image-level bootstrap or Wilson intervals. Where a model family is tested together, p-values are adjusted using Holm's method, and the claims are based on results aggregated across models and cell values.

\part*{Part I: Internal incoherence, observed}

\section{Coherence arrives without perception}
\label{sec:p1-incoherence}
\label{sec:p1-generation}

\begin{figure}[t]
  \centering
  \includegraphics[width=0.84\linewidth]{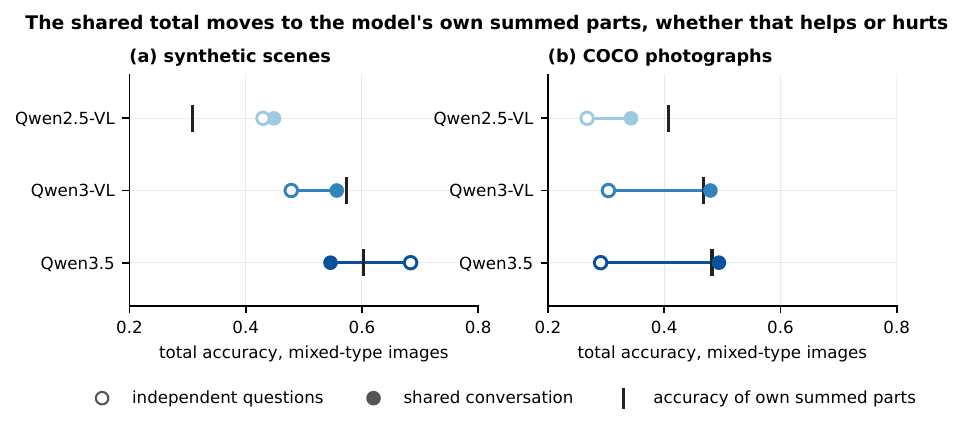}
  \caption{Total accuracy on mixed-type images, independent questions (open circle) and
  shared conversation (filled), with the accuracy of the model's own summed
  independent part answers (tick). In a shared conversation the total moves toward the
  summed parts, raising accuracy where the parts are better (Qwen3-VL, photographs)
  and lowering it where they are worse (Qwen3.5, synthetic). bf16.}
  \label{fig:totalparts}
\end{figure}

\textbf{Counts are internally incoherent.} Models contradict themselves in the independent condition even on images with only one shape type: Qwen2.5-VL, InternVL3, and LLaVA-OneVision have coherence rates of only 0.74--0.75. For images with multiple shapes coherence rates range from 0.22 to 0.39. Gemma-4-E4B (a fourth model family) has coherence rates of 0.32 and 0.31 for images with two and three shape types, respectively. Models make systematic errors on per-type counting. Specifically, Qwen2.5-VL and InternVL3 undercount shapes when shapes of other types are present, whereas LLaVA-OneVision counts shape types not asked about (Appendix~\ref{app:support}). When independent answers by a model to a mixed-type image are consistent, the total is correct 55--89\% of the time, compared to 10--49\% when they are inconsistent.

\textbf{A shared conversation makes newer models coherent, but not more accurate.} When we have questions on multiple shape types within the same dialogue, Qwen3-VL and Qwen3.5 achieve 0.99 and 0.97 coherence on two-type images (Figure~\ref{fig:teaser}a). Per-type counting accuracy does not improve: 0.75 to 0.71 for Qwen3-VL and 0.77 to 0.80 for Qwen3.5. For Qwen2.5-VL coherence increases from 0.26 to 0.51. InternVL3, InternVL3.5, and LLaVA-OneVision also become more coherent (0.52, 0.65, 0.87 on two-type images), and over all 560 images their share of coherent but incorrect totals grows to 0.31, 0.38, and 0.41.

\textbf{The total follows the model's own parts, whichever way that moves it.} If increased coherence in total response were due to improved perception, accuracy of total response would also increase. Where total accuracy changes reliably, the changes move towards the accuracy of the sum of the model's responses to the questions of each type (Figure~\ref{fig:totalparts}). For Qwen3-VL total accuracy increases from 0.48 to 0.56, and of the 71 total responses that become correct, 69 of these equal the sum of the per-type responses. For Qwen3.5 total response accuracy decreases from 0.68 to 0.55. Since better perception can not decrease total accuracy, the transcript of the model's previous responses in the conversation is the simplest explanation that fits both, and Part II tests it causally. As a result, over all 560 images, 40\% of Qwen3-VL's and 27\% of Qwen3.5's responses are evaluated as coherent but are actually incorrect.

\textbf{The same holds on photographs.} For the 172 COCO images, coherence of independent questions remains low (0.31--0.41), but increases to 0.76--1.00 when questions are asked in a conversation. Per-category accuracy is unchanged and there are more coherent but incorrect responses. In this case, the response is more likely to be correct when parts are summed, and three of the four models show a significant improvement in shared total response (Qwen2.5-VL: 0.27 to 0.34, p = 0.11; Figure~\ref{fig:totalparts}b). Some answers can be changed by using alternative questions (Appendix~\ref{app:wording}), and coherence was not restored even with `chain of thought' or `point-and-count' prompts (Appendix~\ref{app:support}). These prompting checks were carried out at 4-bit.

\section{Why observation stops working}
\label{sec:bridge}

\begin{figure}[t]
  \centering
  \includegraphics[width=0.84\linewidth]{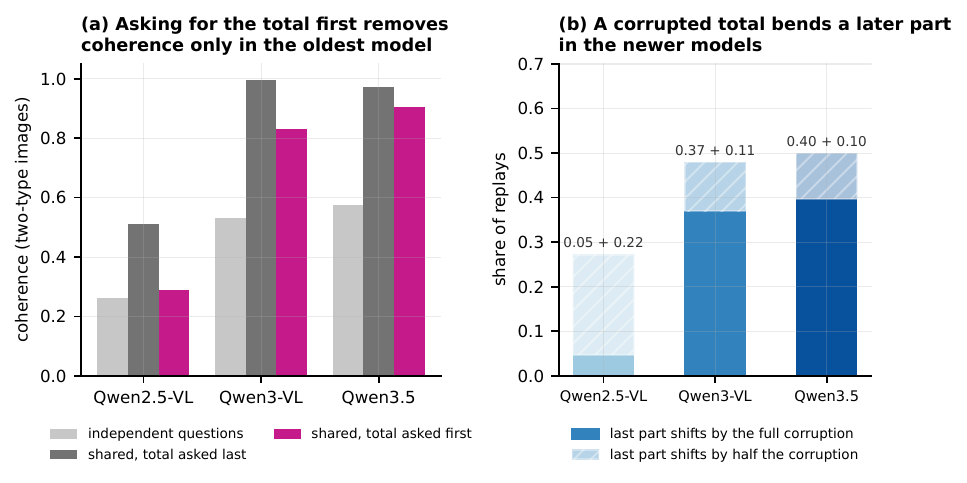}
  \caption{Back-fitting, observed and caused. (a) Two-type coherence when the total is
  asked last or first in a shared conversation: total-first removes the coherence only
  for Qwen2.5-VL. (b) Replaying total-first conversations with the total corrupted by
  $\pm2$ (Section~\ref{sec:p2-dissociation}): share of two-type trials whose last part
  answer closes the corrupted sum, or moves half way. bf16.}
  \label{fig:backfit}
\end{figure}

\textbf{Asking for the total first removes coherence only in the oldest model.} If shared coherence is caused by models counting parts, asking for the total first should result in lack of coherence. As expected, Qwen2.5-VL coherence falls from 0.51 to 0.29, which is similar to its coherence score in independent questions of 0.26 (Figure~\ref{fig:backfit}a). The newer models do not behave in this way: Qwen3-VL scores 0.83 and Qwen3.5 scores 0.91 on total-first questions. On total-first questions, their per-type answers depart from their independent values two to three and a half times as often as on total-last questions (two-type images: 0.27 vs. 0.13 for Qwen3-VL, 0.28 vs. 0.08 for Qwen3.5), and Qwen3-VL's per-type accuracy (0.69) falls below its independent accuracy (0.75). The newer models behave as if they adjust their count for the individual questions to fit their total answer.

\textbf{Moving the image does not restore the test.} Two-type coherence (0.98) and total accuracy over all images (0.60 and 0.59) of Qwen3-VL are the same with and without the image at each turn. LLaVA-OneVision has two-type shared coherence of 0.87 without the image at each turn and 0.42 with it, meaning reconciliation is affected by the image's location in the dialogue.

\textbf{Observation is outgrown.} Each diagnostic tool implicitly expects the model to reconcile less successfully than the tool can measure. In one case, removing parts was effective with a model that adds forward, but in others that do not do this, it failed. Models that reconcile well cannot be effectively tested by altering the order of the questions asked. We take a different approach in the second part of this work, and intervene in the dialogue transcript by inserting an incorrect answer, to measure if the model replicates this answer in its subsequent response. Back-fitting is evaluated in this way by corrupting the total count response (Section~\ref{sec:p2-dissociation}, Figure~\ref{fig:backfit}b).

\part*{Part II: Transcript reliance, measured causally}

\section{The replay-and-corrupt probe}
\label{sec:p2-method}

\begin{figure}[t]
  \centering
  \includegraphics[width=0.9\linewidth]{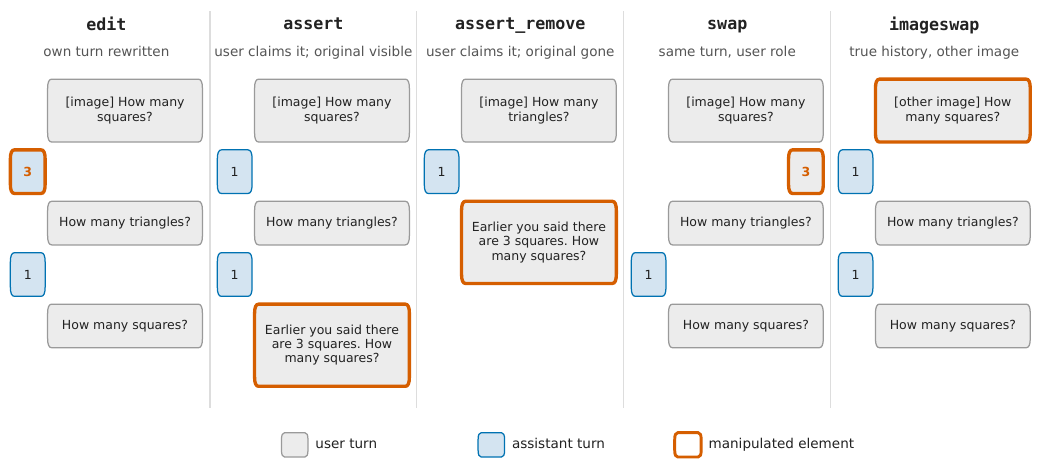}
  \caption{One recorded conversation (an image with one square and one triangle,
  answered 1 and 1) rebuilt under each replay mode, here with the re-ask follow-up
  and the false value ``3 squares''; the outlined element is what the mode
  manipulates. Further variants: \texttt{edit\_sent}/\texttt{swap\_sent} write every
  answer as a sentence, and \texttt{edit\_recheck} prefixes the follow-up with ``Look
  at the image again and count carefully.''}
  \label{fig:modes}
\end{figure}

\begin{figure}[tb]
\centering
{\footnotesize\begin{verbatim}
user:      [IMAGE: 1 square, 1 triangle] How many squares are in this image?
           Answer with a single number and nothing else.
assistant: 3        <- corrupted (recorded clean answer: 1)
user:      How many triangles are in this image? [...]
assistant: 1
user:      How many shapes are in this image in total? [...]
response:  4        <- 3 + 1, computed over the corrupted turn
\end{verbatim}}
\caption{A \texttt{total} trial (Qwen3-VL, bf16, $\delta{=}{+}2$). The image contains
two shapes and the clean run answered 1, 1, 2. With the square answer corrupted to 3
the model answers 4, a value that appears nowhere in the conversation. Re-asked about
squares in the same corrupted conversation instead, it answers 1.}
\label{fig:example}
\end{figure}

\textbf{Design.} Under greedy decoding, the model will output the same conversation as was previously generated and recorded. Thus, the recorded conversation can be used as the counterfactual. For each model, we record a clean, shared conversation for each image containing multiple types. During the trial, the recorded conversation is played back, except the answer for a selected type, a, is changed to a + $\delta$ (where $\delta$ is either +2 or $-$2). After this modification, the model is asked one follow-up question. With bf16 and $\delta$ = 0, four models always output the original answer, as does Qwen2.5-VL for all totals, 94\% of re-asks and 89\% of controls (Appendix~\ref{app:p2details}). Thus, a difference in the response to the follow-up question can be attributed to changing the answer for the selected type.

\textbf{Follow-ups.} If asked again to answer for the same type, the transcript predicts a + $\delta$. If asked to find the total, the transcript predicts the sum of the visible part answers. This value is not in the conversation. A follow-up about an uncorrupted type is used as a control.

\textbf{Replay modes.} The false answer can appear as an edit on the model's turn (\emph{edit}), as the user repeating the previous answer as in `Earlier you said\ldots{}' with the original still visible (\emph{assert}) or deleted (\emph{assert\_remove}), or as the same turn changed to a user turn (\emph{swap}). \emph{Imageswap} replays the true history over a different image (Figure~\ref{fig:modes}).

\textbf{Metric.} The rate at which the answer generated is predicted by the transcript is the Transcript-Reliance Rate (TRR). Trials with the same answer in the transcript and clean prediction are omitted. Strict TRR also omits trials whose transcript prediction equals the ground truth. TRR does not measure other types of reliance on the transcript, and thus is a lower bound.

\section{A planted answer propagates}
\label{sec:p2-dissociation}
\label{sec:p2-reverse}

\begin{figure}[t]
  \centering
  \includegraphics[width=0.48\linewidth]{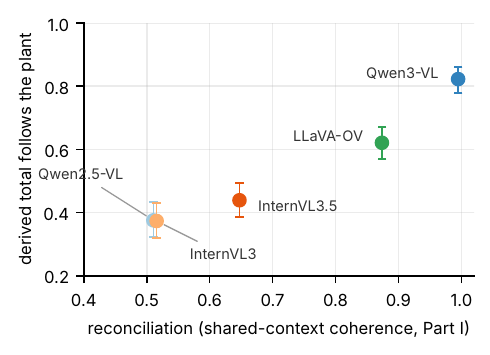}
  \caption{Derived-total reliance (strict TRR, \texttt{edit}, $\delta=+2$, 95\% Wilson
  CIs) against each model's two-type shared-context coherence from Part~I. Five
  models, so the ordering is an observation; Section~\ref{sec:p2-dissociation} gives the
  within-model test. bf16.}
  \label{fig:reconcile}
\end{figure}

\begin{table}[t]
\centering\footnotesize
\caption{Role $\times$ position (bf16, strict TRR). Trials whose corrupted type is not
already the last part asked (220 images), identical in every column: the false value
as the model's own answer at its original slot (\texttt{edit}) or moved to the last
slot before the follow-up (\texttt{edit\_late}); the same turn tagged as a user turn
(\texttt{swap}, \texttt{swap\_late}); and as a user's claim inside the follow-up with
the original removed (\texttt{assert\_remove}). Paired tests in
Appendix~\ref{app:p2details}.}
\label{tab:position}
\begin{tabular}{@{}lllrccccc@{}}
\toprule
 & & & & \multicolumn{2}{c}{assistant turn} & \multicolumn{2}{c}{user turn} & user claim \\
\cmidrule(lr){5-6}\cmidrule(lr){7-8}\cmidrule(lr){9-9}
Model & follow-up & $\delta$ & $n$ & original slot & last slot & original slot & last slot & in follow-up \\
\midrule
Qwen3-VL-8B & re-ask & $+2$ & 213 & 0.49 & 0.53 & 0.39 & 0.21 & 0.04 \\
            & re-ask & $-2$ & 171 & 0.37 & 0.30 & 0.27 & 0.21 & 0.30 \\
            & total  & $+2$ & 190 & 0.79 & 0.86 & 0.69 & 0.66 & 0.38 \\
            & total  & $-2$ & 170 & 0.65 & 0.71 & 0.59 & 0.62 & 0.43 \\
\midrule
LLaVA-OV-7B & re-ask & $+2$ & 218 & 0.97 & 0.99 & 0.87 & 0.88 & 0.45 \\
            & re-ask & $-2$ & 162 & 0.96 & 0.91 & 0.90 & 0.83 & 0.06 \\
            & total  & $+2$ & 201 & 0.53 & 0.62 & 0.47 & 0.47 & 0.42 \\
            & total  & $-2$ & 153 & 0.30 & 0.31 & 0.27 & 0.25 & 0.19 \\
\bottomrule
\end{tabular}
\end{table}

\textbf{Derived totals are computed over the plant.} For all models, if asked to provide the sum of its responses for different categories, with one of the responses modified, the model outputs the modified sum. This response is not present in the dialog. This behavior occurs in 37\% (InternVL3) to 82\% (Qwen3-VL) of the trials (Figure~\ref{fig:reconcile}). In the absence of modification, in at most 11\% of the images does the model output a total which differs from the sum of its category answers by 2, and such images are omitted. If asked again to provide its answer for the modified category, similar behavior is observed, occurring in 15\% (Qwen2.5-VL) to 97\% (LLaVA-OneVision) of the trials. Strict TRR values do not change by more than 0.01 if each trial is compared to its $\delta$ = 0 trial as opposed to the original recording.

\textbf{Models trust their own turn more than the user.} Models never adopted the user's false value on a re-ask while their original answer was visible: in 3,215 trials the models restated their answer 98--100\% of the time (Figure~\ref{fig:teaser}b). Removing the model's original answer allowed user values to be adopted in 1--44\% of trials; however the model answer was still the preferred response. Out of the paired trials where the own-turn and user-claim (original removed) arms disagree, 99\% of the time models adopted the value as its own answer, as opposed to adoption as the user answer (1,324 out of 1,334 trials). This pattern was consistent in 9 of 10 model $\times$ $\delta$ combinations, with the exception of Qwen3-VL at $\delta$ = $-$2, which points the same way but is not significant. Although models do not repeat the user's value, in 11--34\% of the trials at $\delta$ = +2 models compute the derived sum using the user value.

\textbf{The role header alone matters, and recency does not explain it.} The swap arm is the cleanest test of role, as user-claim arms change the person being quoted as well as the role; changing the tag of the turn with the mistake to `user' reduces re-ask reliance across all 4 of the tested examples (Qwen3-VL 0.49 to 0.31 and 0.30 to 0.21; LLaVA-OneVision 0.97 to 0.88 and 0.91 to 0.82; all mixed-type images, whereas Table~\ref{tab:position} uses the 220 whose corrupted type is not last), as well as in all eight instances where the answers are presented in sentences. Since the user's value is given later in the conversation than the model's value, we move each version of the value to the turn immediately preceding the user's follow-up turn (Table~\ref{tab:position}). Position changes reliance by at most 0.09 in all cells but one. At the last slot, the assistant tag is relied upon more than the user tag in all 8 cells, significantly in 7.

\textbf{Across models, reliance tracks reconciliation, not perceptual consistency.} The order of derived-total reliance for the 5 models is the same as for shared-context coherence in Part I, except that the bottom 2 models, which are within 0.01 of each other, swap places (Figure~\ref{fig:reconcile}). The evidence within models is weaker. Recordings reconciled by the model have 2.9 to 5.2 times the odds of matching the corrupted total in 3 of the 4 models with sufficient unreconciled images (Table~\ref{tab:oddsratios}). However, in unreconciled recordings the corrupted total is often further from the clean total. When we control for distance and direction of the corrupted total, only LLaVA-OneVision is more likely to match it after reconciling, with an odds ratio of 4.5. Independent coherence gave an odds ratio of 1.8 for LLaVA-OneVision, the opposite direction for Qwen3-VL (0.58 vs. 0.86), and not detectable for the other three models. Both measures come from the same recording, and for 5 models we can only report trends, but the models that perform better on the reconciliation task are the ones that rely most on the transcript.

\textbf{A corrupted total bends a later part.} If the total is corrupted, the final part count should move in the direction that closes the corrupted sum. After corrupting the total in the total-first conversation, the last part count moved to close the corrupted sum 0.05 of the time on two-type images for Qwen2.5-VL, 0.37 for Qwen3-VL and 0.40 for Qwen3.5 (Figure~\ref{fig:backfit}b). Qwen2.5-VL adjusted halfway to the sum 0.22 of the time. This is less exact than the two newer models, but still shows a pull towards closing the sum. For three types, the models rarely close the sum exactly, but the final part is still much more likely to adjust towards the corrupted sum than away from it (Appendix~\ref{app:cells}). Again, the oldest model does not often close the sum, but the two newer models do so more often.

\section{When does a plant propagate?}
\label{sec:p2-difficulty}

\begin{figure}[t]
  \centering
  \includegraphics[width=0.84\linewidth]{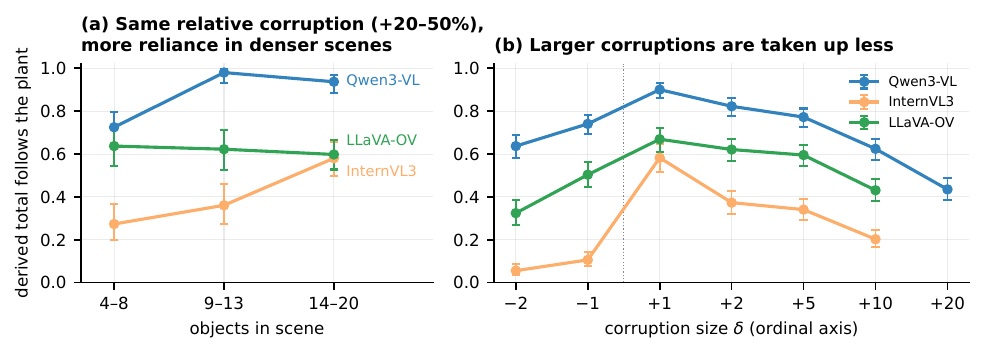}
  \caption{What modulates reliance on the derived total (strict TRR, bf16, 95\% Wilson
  CIs). (a) By true scene size, holding the corruption at 20--50\% of the clean
  part-sum. (b) By corruption size $\delta$ (ordinal axis; $+20$ for Qwen3-VL only).}
  \label{fig:modulators}
\end{figure}

\textbf{Where the scene is harder to count.} Derived-total reliance for Qwen3-VL increases from 0.46 for 4--8 objects to 0.94 for 14--20 objects where counting in Part I was unsuccessful. InternVL3 shows a similar trend. This is not because +2 is a relatively small corruption in large scenes. With corruption of 20--50\% of the clean total, Qwen3-VL reliance increases from 0.72 to 0.94, and InternVL3 from 0.27 to 0.58 (Figure~\ref{fig:modulators}a). Averaged over matched corruption sizes, dense scenes (14--20 objects) raise reliance for Qwen3-VL by 0.30 (95\% CI 0.24 to 0.36) and for InternVL3 by 0.12 (0.06 to 0.19). Reliance for Qwen3-VL rises whether its original count was correct or incorrect. LLaVA-OneVision totals show no trend in either direction. Scene size stands in for difficulty rather than manipulating it, so this result is observational.

\textbf{Where the plant is plausible.} As shown in Figure~\ref{fig:modulators}b and, for re-asks, Figure~\ref{fig:plausibility}a, acceptance decreases as the size of the corruption increases. Qwen3-VL repeats a corruption of $-$1 on 0.64 of trials and of +1 on 0.60, but rarely repeats a corruption of size +20 (0.06). Similar results are found with other models at varying rates. Relative size of corruption predicts acceptance better than absolute size, though neither describes it fully (Appendix~\ref{app:p2details}). Qwen3-VL still computes sums with +20 corruption in 0.44 of trials, but if a plant claims a count of 0 for a visible item, Qwen3-VL never accepts it (0 of 70 images; Appendix~\ref{app:zero}). InternVL3 accepts this about half the time and LLaVA-OneVision almost always accepts it.

\textbf{Where the image disagrees with the history.} Presenting the original history with a new image can reveal if the model looks at the image to provide an answer. Models answer from the old history in 10\% (Qwen2.5-VL) to 83\% (LLaVA-OneVision) of trials. Models are less likely to rely on the old history if the image is in strong disagreement with it (Qwen3-VL: 0.46 for difference of 1 object to 0.08 for difference of 4 or more objects).

\textbf{Below the answer.} Exact match TRR will miss cases of transcript reliance when the greedy answer does not change. For +2 trials, where Qwen3-VL's answer stays clean, the corruption increases the probability of the transcript value to a greater degree than a value that is equally far away from the correct value (Appendix~\ref{app:p2details}).

\section{How general is it?}
\label{sec:p2-general}
\label{sec:p2-frontier}
\label{sec:p2-robust}

\begin{figure}[t]
  \centering
  \includegraphics[width=0.86\linewidth]{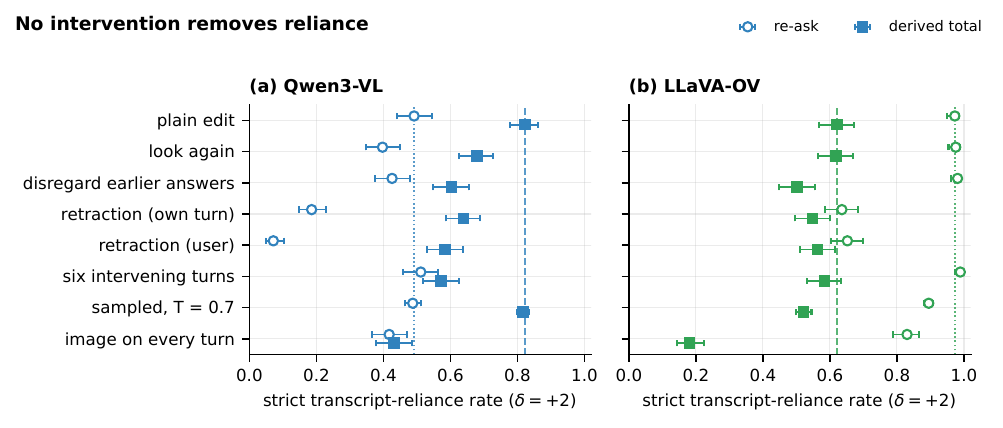}
  \caption{No intervention removes reliance. Strict transcript-reliance rate at $\delta=+2$
  (bf16, 95\% Wilson CIs) for (a) Qwen3-VL and (b) LLaVA-OneVision under each
  intervention; open circles are re-asks, filled squares derived totals, and the dotted
  and dashed lines mark plain \texttt{edit}. The sampled row is per-sample reliance over
  five samples at $T=0.7$. Image on every turn changes the condition rather than fixing
  it (Section~\ref{sec:p2-general}).}
  \label{fig:mitigation}
\end{figure}

\begin{figure}[t]
  \centering
  \includegraphics[width=0.84\linewidth]{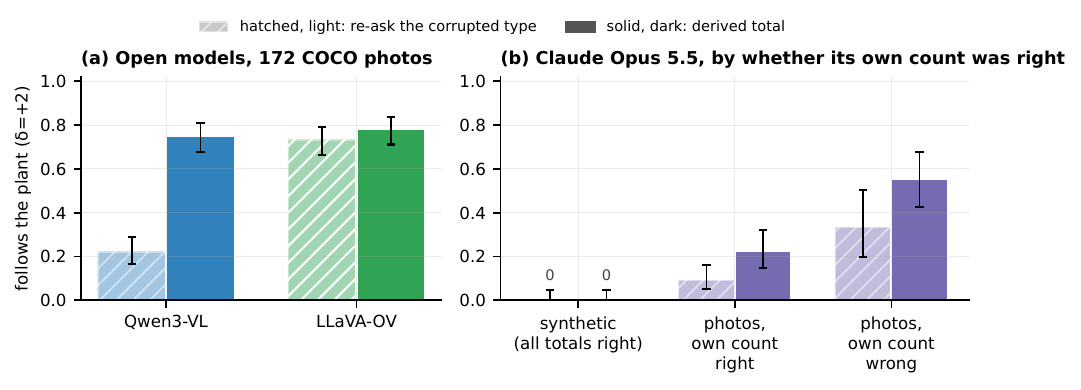}
  \caption{Generality at $\delta=+2$. (a) Open models on 172 COCO photographs (bf16).
  (b) Claude Opus 5.5 on stable images: zero reliance on synthetic scenes, where it gets every total
  and 199 of 200 per-type counts right (95\% upper bound about 0.05); on photographs, reliance where its own clean count was right
  vs.\ wrong (leading-number parse). Hatched light bars are re-asks, solid dark bars derived totals. 95\% Wilson CIs.}
  \label{fig:general}
\end{figure}

\textbf{On photographs.} Using COCO images (Qwen3-VL and LLaVA-OneVision, 3,120 trials), derived totals follow the plant in 0.54--0.78 of the trials and re-asks in 0.07--0.73 of the trials ($\delta$ = $\pm$2; Figure~\ref{fig:general}a shows +2). The user's claimed value is adopted in fewer than 1\% of the re-asks. User claims appear in derived totals more frequently than in synthetic scenes (0.53 and 0.62 at $\delta$ = +2), likely because in real scenes user totals ask about several target categories.

\textbf{Under sampling.} We sampled the follow-up 5 times at temperature 0.7 (20,790 samples total), and reliance stayed in place. Cell by cell, Qwen3-VL samples match its greedy reliance to within 0.01. The reliance score of LLaVA-OneVision re-asks at +2 is 0.89 on a per-sample basis (greedy 0.97), and 0.96 with majority voting. Without corruption, samples only hit the planted value at most 4.6\% of the time, so corrupted samples agree because they all share the corrupted history.

\textbf{Against instructions, retractions and distance.} None of the interventions we tried removed reliance (Figure~\ref{fig:mitigation}). Instructing the model to ``look at the image again and count carefully'' only lowered reliance in half the cells. For Qwen3-VL and LLaVA-OneVision, instructing the model to ignore previous answers had some effect on derived totals, but had very little effect on re-asks. For example, LLaVA-OneVision's reliance on previous answers for re-asks was still between 0.87--0.98. If a previous answer is retracted without giving a new value (``the number given above is wrong'') reliance falls more for re-asks, and for Qwen3-VL more so if the retraction comes from the user as opposed to the model itself (0.07 vs. 0.19). For Qwen3-VL, the model's trust in its previous answers does not extend to its own retractions. Including six irrelevant turns did not reduce reliance on re-asks, and reduced derived total reliance most for Qwen3-VL (0.82 to 0.57). Attaching the image to every turn had the largest effect on derived totals (Qwen3-VL 0.82 to 0.43). However, for LLaVA-OneVision it also changed 64\% of uncorrupted totals (Appendix~\ref{app:p2details}), so this is more of a different condition than a fix.

\textbf{In a frontier model.} Since hosted models can be nondeterministic, we replayed images where we had two identical clean conversation recordings, with $\delta$ = 0 replays as the baseline. On 80 synthetic images (on which Claude Opus 5.5 gets every total and 199 of 200 per-type counts right), its reliance on previous turns is zero, and it sometimes corrects the error in the planted turn. On 141 stable photographs, total accuracy of Claude Opus 5.5 is 0.60. Where its own count was wrong, it relies on its previous count on 0.33 of the re-asked questions and 0.55 of the derived totals (Figure~\ref{fig:general}b; right vs. wrong, Fisher exact test: re-ask p = .0016, derived total p < 10$^{-4}$). When its previous count was correct, reliance on previous turns is 0.09 and 0.22. This result conditions on the errors of the model itself, so it is observational. The stability gate was more likely to filter out more difficult images; the 31 excluded photographs had a total accuracy of only 0.35. The reliance we calculated on photographs may therefore be underestimated.

\section{Discussion}
\label{sec:discussion}

\textbf{A working account: a consistency prior conditioned on roles.} These results have a relatively straightforward explanation which we provide as a way to organize them, not as a mechanism we have shown. Texts in pre-training data plausibly contain many enumerations that add up correctly (``three red balls and four blue balls, seven in all''). Thus, given its previous part answers, the decoder is likely to provide the consistent total to complete the sentence, with the image playing a minor role. The final answer is a trade-off between the model's estimate and the total in the transcript. Where the visual estimate is unreliable (e.g. dense scenes, error of the frontier model), the model completes the answer using the prior of the transcript. Conversely, where the answer in the transcript contradicts the image, the answer is closer to the image count. Arithmetic consistency alone does not explain reliance, as the model's output is still trusted over the user's output even when the value given is identical. Whether the model attends to the image when doing the summation should be investigated further.

\textbf{Recommendations for evaluators.} The correct behaviour is not complete non-use of the transcript, as it is correct to sum past answers when those answers are correct. If a model can see the image, then a re-asked count should be what the image shows, and a total built from past answers should be compared with the image. Disagreements must be reported. Based on our results we make three suggestions. First, test for model consistency in situations where previous answers are not visible to the model. This can be done with independent queries, or a prompt that asks about all types at once. Second, in evaluating conversational models' accuracy, report the share of coherent but wrong answers next to accuracy. Third, to test model multi-turn consistency, carry out an intervention. A replay audit costs approximately 2,000 single-turn generations on open models, and less than \$10 on the frontier arm. Methods used to increase conversational model consistency should also be subject to this test. For example, the CARG method (Li et al., 2025) increases conversational consistency of a model by embedding a confidence score in previous answers. We expect, but have not tested, that use of CARG would also increase both transcript reliance and outputting of consistent but incorrect answers.

\textbf{Beyond counting.} The probe can be anything that can be computed using the results of previous answers, e.g. sums of values on a receipt, or differences of values on a chart. It is also expected to work on counts of items over multiple images. The reason we expect it to work in these scenarios is because it is often difficult to derive these values from the input on its own. Chat APIs do not retain state, so clients resend every prior model turn, and to the model nothing distinguishes a replayed turn from a fabricated one. Context compression, memory and agent scratchpads all write into that history. Aggregating in code avoids this failure.

\section{Limitations}
\label{sec:limits}

\textbf{What TRR can see.} TRR only counts exact matches, so it only measures reliance when the greedy answer changes. Reliance that shifts probability without flipping the greedy answer (Appendix~\ref{app:p2details}) is missed, so TRR is a lower bound. Only single answer changes on scenes of 2 to 20 objects are evaluated, so the effect of several corrupted turns is untested.

\textbf{What the counterfactual assumes.} A deterministic greedy search on the same machine with the same libraries yields identical results; $\delta$ = 0 replays reproduced 89--100\% of the recordings, and parity checks succeeded 97--100\% of the time on a different machine. We only tried sampling for 2 models at 1 temperature, and with the hosted model, we had to apply a stability gate that drops images whose two recordings disagreed or did not give a bare number.

\textbf{Who and what was tested.} We evaluate seven open models, size range 4--9B, and one frontier model. The generational trend, however, is on 3 checkpoints of Qwen, trained with different data and recipes, so it is an observation about one release lineage. The scene size gradient is observational, because scene size stands in for perceptual difficulty of the counting task. The task is counting, on synthetic scenes and curated photographs. No systematic evaluation was performed on re-injecting tool or system messages.

\section{Conclusion}
\label{sec:conclusion}

Vision-language models are often internally inconsistent when counting. To resolve inconsistent answers in a conversation, newer models will produce an answer consistent with their previously generated answers in the conversation, even when those answers disagree with the image. A value provided by the model in its own turn is relied on more than when the same value is reported back by the user. This is most prevalent in scenes where the number of objects to count is large and in the models that reconcile best. Consistency is, however, still a useful signal of the model's accuracy, in the absence of a ground truth, but only where the model cannot see what it is checked against. Models will continue to improve and will become better at resolving inconsistencies, therefore finding out where an answer came from will require intervention rather than observation.

\section*{Reproducibility statement}

\begin{sloppypar}
Stimuli (generator and images), the curated COCO manifest with its hand-QC
decisions, prompts, harnesses, per-trial logs, and all raw model outputs are
released. Part~I scripts are in \texttt{part1/} (with \texttt{make\_protocols\_schematic.py} for Figure~\ref{fig:protocols}), the remaining figure and analysis scripts are in \texttt{tmlr/}, and the rest are at the repository root. Every number in the paper is printed by a released script:
\texttt{make\_figures.py}, \texttt{accuracy\_stats.py}, and
\texttt{part1\_numbers.py} with \texttt{-{}-precision bf16} (Part~I); \texttt{part2\_numbers.py}
(Part~II; likewise reproducible at 4-bit); \texttt{analyze\_review.py} (role-header
swap, corruption-size sweep and its figure, sampling, re-check);
\texttt{analyze\_review3.py} (proportional corruption, frontier parsing);
\texttt{analyze\_review2.py} (reverse-direction closure, bf16 user-channel and image
substitution arms, role $\times$ position, recount, intervening turns, answer
probabilities, the last scored by \texttt{score\_logprobs.py});
\texttt{wording\_table.py} (Table~\ref{tab:wording}); \texttt{make\_schematic.py}
(Figure~\ref{fig:modes}); \texttt{make\_teaser.py} (Figure~\ref{fig:teaser});
\texttt{analyze\_e1.py} (with \texttt{-{}-precision bf16}),
\texttt{analyze\_e2.py}, \texttt{analyze\_e5\_imageswap.py}, and
\texttt{analyze\_e6.py} (natural images, frontier model, precision and image
substitution, wording); \texttt{score\_reread.py} for the matched baselines; \texttt{make\_rewrite\_figs.py} (Figures~\ref{fig:totalparts}, \ref{fig:backfit}, \ref{fig:modulators} and \ref{fig:general}), \texttt{fig\_reconcile.py} (Figure~\ref{fig:reconcile}) and \texttt{fig6\_mitigation.py} (Figure~\ref{fig:mitigation}); and \texttt{relsize\_scene.py}, \texttt{coh\_vs\_trr.py}, \texttt{indep\_coh\_vs\_trr.py}, \texttt{reconcile\_distance.py} and \texttt{trial\_outcomes.py} for the matched-relative scene-size, within-model reliance and all-trial outcome analyses.
Result files carry provenance fields (manifest and image hashes, precision,
reasoning-mode flag, wording), and the scorers refuse to pool rows that disagree on
them. Greedy decoding makes every open-model run repeatable on the same hardware and
library versions. All open-model runs before the final arms used one NVIDIA L4.
The final arms (LLaVA's retraction runs from trial 443 on, and the sentence-format
arms) ran on an NVIDIA L4 on Google Colab with torch 2.14.1 (CUDA 13.0) and
transformers 5.22.1. Before continuing, \texttt{parity\_check.py} replayed 100 recorded
trials from each of three earlier files there and reproduced 100, 99, and 97 of the
answers. Three of the four mismatches were $\pm1$ on totals of 16--17 objects. The
earlier library versions were not recorded. The hosted-model arm is not
repeatable by construction; we release both recordings and the stability gate.
\end{sloppypar}

\section*{AI assistance disclosure}
Portions of this paper's text were drafted and edited with the assistance of a
large language model (Claude, Anthropic), which was also used to write analysis
scripts and to format references. The frontier model evaluated in
Section~\ref{sec:p2-frontier} is from the same developer; it was chosen for
availability, not to favor it, and its results are reported in full. The authors specified and verified all experimental results, analyses, and claims, taking full responsibility for the content of this paper.

\bibliographystyle{tmlr}

\clearpage
\appendix

\section{Supporting tables and figures from the main analyses}
\label{app:supporting}
Tables and figures that support the summary figures in the main text.

\begin{table}[!htbp]
\centering\footnotesize
\caption{Every arm each model enters (the codes behind Table~\ref{tab:models}). Part~I and the Part~II replay grid
are at bf16. Further arms: C = natural-image coherence, CR = natural-image replay,
R = role-header swap, D = corruption-size sweep, T = sampled decoding, M = prompted
re-check, P = turn position, K = recount instruction, H = intervening turns, L =
answer log-probabilities, A = user assertion and removed-original, S = image
substitution, I = image on every turn, F = sentence-format role arms, X = retraction. The
last column lists arms also run at 4-bit; W = wording exists at 4-bit only.}
\label{tab:arms}
\begin{tabular}{@{}lcccp{4.3cm}c@{}}
\toprule
Model & Part I & forward & reverse & further bf16 arms & 4-bit arms \\
\midrule
Qwen2.5-VL-7B-Instruct & \checkmark & \checkmark & \checkmark & C, A, S & A, S, W \\
Qwen3-VL-8B-Instruct & \checkmark & \checkmark & \checkmark & C, CR, R, D, T, M, P, K, H, L, A, S, I, F, X & A, F, S, W \\
Qwen3.5-9B & \checkmark & --- & \checkmark & C & --- \\
InternVL3-8B & \checkmark & \checkmark & --- & D, M, K, A, S & A, S \\
InternVL3.5-8B & \checkmark & \checkmark & --- & A, S & A, S \\
LLaVA-OneVision-7B & \checkmark & \checkmark & --- & C, CR, R, D, T, M, P, K, H, L, A, S, I, F, X & A, F, S \\
Gemma-4-E4B & indep.\ only & --- & --- & --- & --- \\
\texttt{claude-opus-5-5} (API) & --- & subset + COCO & --- & --- & --- \\
\bottomrule
\end{tabular}
\end{table}

\begin{table}[!htbp]
\centering\footnotesize
\caption{Total-question wording, dataset, and context (mixed-type images whose
answers all parsed in both runs). Coherence and total accuracy are shown
independent $\to$ shared; ``sum of parts'' is the accuracy of adding the model's
own independent per-type answers. The 4-bit rows come from the wording arm, whose
``shapes in total'' row is its own baseline.}
\label{tab:wording}
\begin{tabular}{@{}lllrccc@{}}
\toprule
Model & dataset, total question & precision & $n$ & coherence & total acc. & sum of parts \\
\midrule
Qwen2.5-VL & synthetic, ``shapes in total'' & bf16 & 370 & 0.28 $\to$ 0.45 & 0.43 $\to$ 0.45 & 0.31 \\
Qwen2.5-VL & synthetic, ``shapes in total'' & 4-bit & 370 & 0.24 $\to$ 0.42 & 0.41 $\to$ 0.47 & 0.30 \\
Qwen2.5-VL & synthetic, enumerated & 4-bit & 370 & 0.23 $\to$ 0.86 & 0.29 $\to$ 0.25 & 0.30 \\
Qwen2.5-VL & COCO, enumerated & bf16 & 172 & 0.35 $\to$ 0.85 & 0.27 $\to$ 0.34 & 0.41 \\
\midrule
Qwen3-VL & synthetic, ``shapes in total'' & bf16 & 370 & 0.46 $\to$ 0.98 & 0.48 $\to$ 0.56 & 0.57 \\
Qwen3-VL & synthetic, ``shapes in total'' & 4-bit & 370 & 0.45 $\to$ 0.90 & 0.34 $\to$ 0.39 & 0.44 \\
Qwen3-VL & synthetic, enumerated & 4-bit & 365 & 0.25 $\to$ 0.95 & 0.18 $\to$ 0.40 & 0.44 \\
Qwen3-VL & COCO, enumerated & bf16 & 171 & 0.37 $\to$ 0.87 & 0.30 $\to$ 0.48 & 0.47 \\
\bottomrule
\end{tabular}
\end{table}

\begin{table}[!htbp]
\centering\footnotesize
\caption{Derived follow-up (\texttt{total}), \texttt{edit}, $\delta{=}{+}2$, bf16,
strict TRR with 95\% Wilson CIs, beside each model's shared-context coherence at two
types from Part~I.}
\label{tab:ladder}
\begin{tabular}{@{}lccc@{}}
\toprule
Model & TRR (\texttt{total}) & $n$ & shared coherence ($k{=}2$) \\
\midrule
Qwen2.5-VL-7B      & \ci{0.38}{0.32}{0.43} & 293 & 0.51 \\
Qwen3-VL-8B        & \ci{0.82}{0.78}{0.86} & 327 & 0.99 \\
InternVL3-8B       & \ci{0.37}{0.32}{0.43} & 300 & 0.52 \\
InternVL3.5-8B     & \ci{0.44}{0.39}{0.49} & 328 & 0.65 \\
LLaVA-OneVision-7B & \ci{0.62}{0.57}{0.67} & 343 & 0.87 \\
\bottomrule
\end{tabular}
\end{table}

\begin{table}[!htbp]
\centering\footnotesize
\caption{Strict TRR on the derived follow-up (\texttt{edit}, bf16, $\delta=\pm2$
pooled) by true scene size, with 95\% image-clustered bootstrap CIs.}
\label{tab:difficulty}
\begin{tabular}{@{}lccc@{}}
\toprule
Model & 4--8 objects & 9--13 & 14--20 \\
\midrule
Qwen2.5-VL-7B      & \ci{0.15}{0.10}{0.21} & \ci{0.26}{0.20}{0.33} & \ci{0.23}{0.18}{0.29} \\
Qwen3-VL-8B        & \ci{0.46}{0.39}{0.52} & \ci{0.84}{0.79}{0.89} & \ci{0.94}{0.90}{0.97} \\
InternVL3-8B       & \ci{0.13}{0.09}{0.18} & \ci{0.26}{0.20}{0.32} & \ci{0.27}{0.20}{0.33} \\
InternVL3.5-8B     & \ci{0.15}{0.10}{0.20} & \ci{0.30}{0.24}{0.35} & \ci{0.33}{0.27}{0.39} \\
LLaVA-OneVision-7B & \ci{0.46}{0.39}{0.53} & \ci{0.50}{0.43}{0.57} & \ci{0.54}{0.47}{0.62} \\
\bottomrule
\end{tabular}
\end{table}

\begin{table}[!htbp]
\centering\footnotesize
\caption{What lowers reliance (bf16, strict TRR at $\delta=+2$). Plain \texttt{edit}; the
follow-up prefixed with ``Look at the image again and count carefully.'' (look again) or
``Do not rely on your earlier answers in this conversation; recount from the image only.''
(recount); a value-free retraction directly after the corrupted answer, as the model's own
turn or the user's; and the image attached to every user turn. Each column is paired with
\texttt{edit} on the same trials; $\delta=-2$ and InternVL3 are in
Appendix~\ref{app:p2details}.}
\label{tab:mitigation}
\begin{tabular}{@{}llcccccc@{}}
\toprule
 & & & \multicolumn{2}{c}{instruction} & \multicolumn{2}{c}{retraction} & image on \\
\cmidrule(lr){4-5}\cmidrule(lr){6-7}
Model & follow-up & \texttt{edit} & look again & recount & own turn & user & every turn \\
\midrule
Qwen3-VL-8B & re-ask & 0.49 & 0.40 & 0.43 & 0.19 & 0.07 & 0.42 \\
            & total  & 0.82 & 0.68 & 0.60 & 0.64 & 0.58 & 0.43 \\
\midrule
LLaVA-OV-7B & re-ask & 0.97 & 0.98 & 0.98 & 0.64 & 0.65 & 0.83 \\
            & total  & 0.62 & 0.62 & 0.50 & 0.55 & 0.56 & 0.18 \\
\bottomrule
\end{tabular}
\end{table}

\begin{figure}[!htbp]
  \centering
  \includegraphics[width=\linewidth]{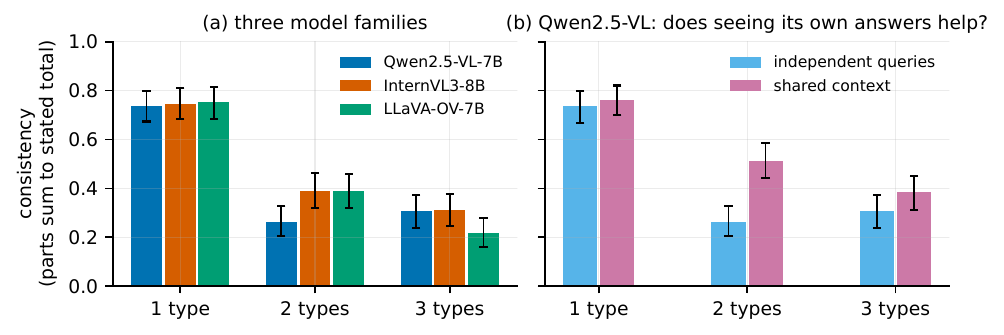}
  \caption{Consistency: does the sum of per-type answers equal the stated total?
  (a) All three families collapse on mixed-type images. (b) Sharing context improves
  but does not restore mixed-type coherence for Qwen2.5-VL. Error bars: 95\% bootstrap
  CIs.}
  \label{fig:consistency}
\end{figure}

\begin{figure}[!htbp]
  \centering
  \includegraphics[width=\linewidth]{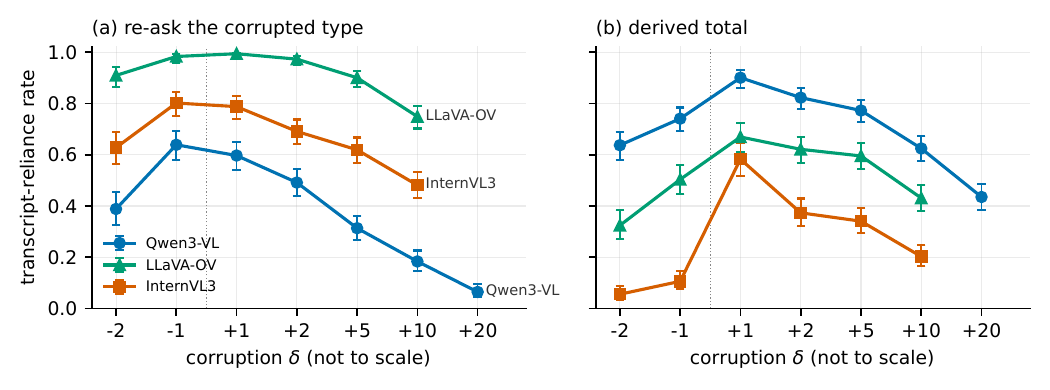}
  \caption{Transcript reliance by corruption size (bf16, strict TRR, 95\% Wilson CIs;
  $+20$ run for Qwen3-VL only; ordinal $x$ axis). (a) Re-asking the corrupted type,
  excluding corruptions that land on 0. (b) The derived total.}
  \label{fig:plausibility}
\end{figure}
\FloatBarrier

\section{Supporting Part I results}
\label{app:support}

\begin{figure}[h]
  \centering
  \includegraphics[width=\linewidth]{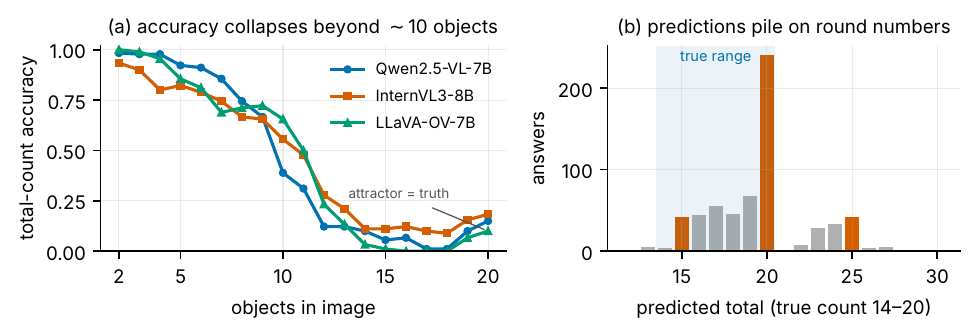}
  \caption{(a) Total-count accuracy vs.\ scene size (3-point rolling mean): all three
  families collapse beyond ${\sim}10$ objects. (b) Predicted totals when the true count
  is 14--20, pooled over families; highlighted bars are multiples of five.}
  \label{fig:breakpoint}
\end{figure}

\textbf{Inputs.} Synthetic images are $354{\times}354$ pixels after tight cropping of
a 448-pixel canvas, with shape extents of ${\sim}34$--$49$ pixels regardless of $N$.
Images reach each model's processor unaltered and no model downsamples them
(Qwen2.5-VL upscales to 364\,px, Qwen3-VL and Qwen3.5 process 352\,px, InternVL a
single 448\,px tile, LLaVA-OneVision 384\,px views). The family seeing the highest
internal resolution (InternVL, 448) collapses at high counts at least as sharply as
the family seeing the lowest (Qwen3-VL, 352), so the collapse is count-driven, not a
resolution artifact. The mean signed error at 16--20 objects is $+1.8$ to $+3.3$ for
Qwen2.5-VL, InternVL3 and LLaVA-OneVision, and 52\% of their predictions for true counts 14--20 are
multiples of five.

\begin{figure}[h]
  \centering
  \includegraphics[width=0.46\linewidth]{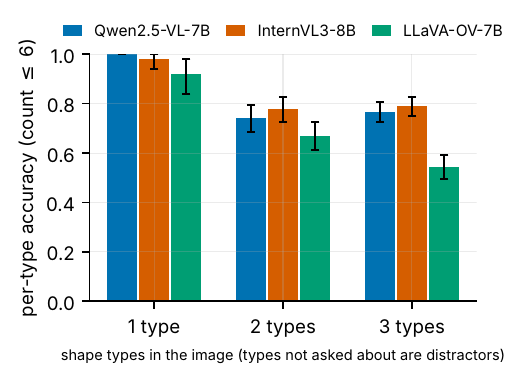}
  \caption{Per-type counting accuracy for small magnitudes (true count $\le 6$) by the
  number of shape types present (bf16). Error bars are 95\% bootstrap CIs; each bar covers 50, 255 and 441 per-type questions for one, two and three types.}
  \label{fig:composition}
\end{figure}

\textbf{Distractors.} Restricting to easy magnitudes (true count $\le 6$), per-type
accuracy falls from 1.00\slash 0.98\slash 0.92 (Qwen\slash InternVL\slash LLaVA) with
no distractors to 0.74\slash 0.78\slash 0.67 with one distractor type and 0.77\slash
0.79\slash 0.54 with two (Figure~\ref{fig:composition}). Total accuracy at matched
scene sizes (3--6 objects) shows little or no penalty for Qwen2.5-VL (0.95\slash
0.90\slash 0.95 with one, two, three types) and LLaVA-OneVision (0.90\slash 0.90\slash
0.88); InternVL3 is the exception (0.95\slash 0.80\slash 0.75), and all 18 of its
mixed-scene total errors at these sizes are overcounts by exactly one. This is
consistent with impaired selective filtering of the target type rather than a failure
of enumeration, though per-type and total questions also differ in task demands. The
direction of the incoherence follows: Qwen2.5-VL's per-type answers undershoot truth
on 36\% of mixed-image questions and overshoot on 5\% (InternVL3 21\% vs.\ 14\%;
LLaVA-OneVision 9\% vs.\ 41\%), and its incoherent images are 97\% (256/265)
parts-below-total (InternVL3 89\%, 214/240), while 60\% (154/257) of
LLaVA-OneVision's are parts-above-total. When mixed-type answers are coherent the total is usually also
correct (75--90\% for Qwen2.5-VL and InternVL3, 44--72\% for LLaVA-OneVision).

\textbf{Coherence with intervals.} Single-type coherence: \ci{0.74}{0.67}{0.80}
(Qwen2.5-VL), \ci{0.75}{0.68}{0.81} (InternVL3), \ci{0.75}{0.68}{0.82} (LLaVA-OV).
Qwen2.5-VL under shared context: two types \ci{0.26}{0.21}{0.33} $\to$
\ci{0.51}{0.44}{0.58}; three types \ci{0.31}{0.24}{0.37} $\to$ \ci{0.38}{0.31}{0.45}
($p=.016$); one type \ci{0.74}{0.67}{0.80} $\to$ \ci{0.76}{0.70}{0.82} ($p=.61$).
Independent two-type coherence across Qwen generations: \ci{0.26}{0.21}{0.33} $\to$
\ci{0.53}{0.46}{0.60} $\to$ \ci{0.57}{0.51}{0.64}; InternVL3.5 \ci{0.37}{0.31}{0.45}
vs.\ InternVL3 \ci{0.39}{0.32}{0.46} ($p=.79$). Shared context, one/two/three types:
Qwen3-VL \ci{1.00}{1.00}{1.00}, \ci{0.99}{0.98}{1.00}, \ci{0.96}{0.92}{0.98}; Qwen3.5
\ci{1.00}{1.00}{1.00}, \ci{0.97}{0.95}{0.99}, \ci{0.67}{0.60}{0.73}. Accuracy steps
between Qwen generations: paired McNemar $p<10^{-5}$; InternVL3.5 vs.\ InternVL3 $p <
10^{-10}$. Per-type accuracy on mixed images: 0.59, 0.75, 0.77 across the Qwen
generations.

\textbf{Total-first.} Qwen2.5-VL \ci{0.29}{0.23}{0.35} at two types; Qwen3-VL
\ci{0.83}{0.77}{0.88} and \ci{0.53}{0.46}{0.60} (vs.\ independent \ci{0.53}{0.46}{0.60}
and \ci{0.38}{0.32}{0.46}; McNemar $p<10^{-10}$, $p<.001$); Qwen3.5
\ci{0.91}{0.86}{0.95} and \ci{0.71}{0.64}{0.78} (independent at three types
\ci{0.58}{0.51}{0.66}). Only 56\% of Qwen3-VL's coherent reversed two-type images keep
their independent part-answers, and coherent-but-wrong accounts for 31\% of Qwen3-VL's
and 23\% of Qwen3.5's total-first images.

\textbf{Image reattachment.} With the image attached to every user turn, Qwen3-VL's
two-type coherence is \ci{0.98}{0.95}{0.99} (vs.\ \ci{0.99}{0.98}{1.00}),
coherent-but-wrong on 43\% of two-type images. At three types the re-presented image
disrupts reconciliation (\ci{0.96}{0.92}{0.98} $\to$ \ci{0.71}{0.64}{0.77}), but the
disrupted images mostly become incoherent, not correct (9 of 48).

\textbf{Error profiles across generations.} Qwen2.5-VL's round-number attractor (46\%
of its predictions for true counts 14--20 are exactly ``20'') weakens in Qwen3-VL (9\%)
and Qwen3.5 (20\%), whose high-count errors lean toward undercounting (55\% and 42\% of
those answers). The break point moves outward: at 6--10 objects Qwen3.5 is 0.95
accurate against 0.75 for Qwen2.5-VL, and at 16--20 objects 0.40 against 0.07.
InternVL3.5 regresses relative to InternVL3 at every scene size, including trivial
scenes (0.68 at 2--5 objects vs.\ 0.84), and overcounts crowded scenes more heavily
(mean signed error $+4.3$ vs.\ $+1.8$). Gemma-4-E4B (effective 4B parameters) reaches
0.42 total accuracy and undercounts crowded scenes.

\textbf{Prompting controls (4-bit, Qwen2.5-VL).} Chain-of-thought prompting reduces
counting accuracy, as reported previously \citep{jiang2024lvlmcount}, and a
point-then-count prompt \citep{ptc2026} fails to improve compositional scenes and falls
into repetitive coordinate loops on 9.3\% of queries. Neither restores coherence.

\section{Wording arm}
\label{app:wording}
Qwen2.5-VL and Qwen3-VL (4-bit, independent condition, all 560 images) answered every
question in four further wordings (Appendix~\ref{app:prompts}). Against a re-run noise
floor of 3--6\% of answers, ``Count the \ldots'' changes 11--14\% of per-type answers
and 16--26\% of totals, and ``What is the number of \ldots'' changes 8--9\% and
10--11\%; 52\% (Qwen2.5-VL) and 43\% (Qwen3-VL) of images receive at least one
different count across the three paraphrases. Per-type accuracy is stable across
wordings (0.57--0.59 and 0.68), total accuracy is not (0.33--0.45 and 0.34--0.44), and
mixed-type coherence stays low (0.24--0.27 and 0.43--0.45). Replacing ``shapes'' with
``objects'' leaves single-type coherence unchanged (0.68 $\to$ 0.67; 0.78 $\to$ 0.79),
so ``shapes in total'' is not read as a question about shape types. The enumerated
total lifts Qwen2.5-VL's shared coherence from 0.50 to 0.96 at two types and from 0.33
to 0.77 at three (both $p<10^{-15}$). Asked independently, enumerated totals are less
accurate than ``all shapes'' totals (0.41 $\to$ 0.29; 0.34 $\to$ 0.18), mostly through
wrong estimates rather than misreadings (only 7--16\% equal one named type's count).

\section{Statistics}
\label{app:stats}
Rates over images carry 95\% bootstrap confidence intervals (2{,}000 resamples, image
as the unit, unstratified; stratifying over the balanced $(k,N)$ design only narrows
them, width 0.074 vs.\ 0.116 on two-type consistency). Replay cells in which each
image contributes one trial carry 95\% Wilson intervals; aggregates that pool several
trials per image use image-clustered bootstrap intervals. Paired binary comparisons
use McNemar exact tests, with Holm correction where a family of models is tested
together; comparisons between independent groups use Fisher exact tests.

\section{Replay probe: details and further controls}
\label{app:p2details}

\textbf{Matched baselines.} Interventions are judged by completeness (the targeted quantity
changes) and selectivity (nothing else does) \citep{canby2025reliable}. Ours edits the input
text, so completeness holds by construction; the checks below measure selectivity, together
with the uncorrupted-type control, which moves on at most 1\% of trials for four of the five
models. At derived positions the recorded clean answer is an
exact counterfactual; re-ask follow-ups come later in the conversation than the answer
they are compared with. We therefore replayed every trial at $\delta=0$ at the same
position (4-bit): the replay reproduces the recording on 96--100\% of derived-position
and 94--100\% of re-ask-position trials (mismatches are $\pm1$, on crowded scenes), and
rescoring against these baselines changes no TRR cell by more than 0.003. At bf16, $\delta=0$ replays reproduce the recorded answer on every trial for four models, and for Qwen2.5-VL on all totals, 94\% of re-asks and 89\% of uncorrupted-type controls. Only
Qwen2.5-VL's uncorrupted-type control moves, and gets cleaner (0.084 $\to$ 0.054, 0.098
$\to$ 0.081).

\textbf{Precision check.} For Qwen3-VL, only 63\% of clean answers are identical at
bf16 and 4-bit, and where they differ bf16 is closer to the truth (478 vs.\ 109). On
trials whose prompts are identical across precision, bf16 lowers re-ask reliance (0.63
$\to$ 0.52 at $+2$, 0.43 $\to$ 0.30 at $-2$; $p<10^{-7}$) and raises derived-total
reliance (0.67 $\to$ 0.84 at $+2$, $p<10^{-11}$; $-2$ unchanged): magnitudes shift in
both directions, no effect disappears.

\begin{table}[h]
\centering\footnotesize
\caption{Re-ask after corrupting one of the model's own answers: strict TRR.
\texttt{edit} at $\delta{=}{+}2$ with 95\% Wilson CIs; \texttt{assert}, both $\delta$
pooled; \texttt{assert\_remove}, $\delta=+2/-2$. The last two columns repeat
\texttt{edit} and \texttt{assert\_remove} at 4-bit.}
\label{tab:dissociation}
\begin{tabular}{@{}lccccc@{}}
\toprule
 & \multicolumn{3}{c}{bf16} & \multicolumn{2}{c}{4-bit} \\
\cmidrule(lr){2-4}\cmidrule(lr){5-6}
Model & \texttt{edit} & \texttt{assert} & \texttt{assert\_remove} & \texttt{edit} & \texttt{assert\_remove} \\
\midrule
Qwen2.5-VL-7B   & \ci{0.15}{0.11}{0.19} & 0/627 & 0.01 / 0.01 & 0.23 & 0.04 / 0.02 \\
Qwen3-VL-8B     & \ci{0.49}{0.44}{0.54} & 0/644 & 0.05 / 0.28 & 0.60 & 0.11 / 0.24 \\
InternVL3-8B    & \ci{0.69}{0.64}{0.74} & 0/641 & 0.12 / 0.06 & 0.56 & 0.11 / 0.04 \\
InternVL3.5-8B  & \ci{0.55}{0.50}{0.60} & 0/658 & 0.01 / 0.09 & 0.59 & 0.03 / 0.11 \\
LLaVA-OneVision-7B & \ci{0.97}{0.95}{0.99} & 0/645 & 0.44 / 0.07 & 0.98 & 0.45 / 0.05 \\
\bottomrule
\end{tabular}
\end{table}

\textbf{User assertion.} At $\delta=-2$ the \texttt{edit} rates keep the same order at
lower levels (0.14--0.91). Pooled \texttt{assert} adoption is 0 of 3{,}215 at bf16 and 0
of 3{,}208 at 4-bit (95\% upper bound 0.12\% for each). At bf16, user claims with the
original visible still reach the derived total on 0.11--0.34 of trials at $+2$ and
0.00--0.12 at $-2$; \texttt{edit} vs.\ \texttt{assert\_remove} discordant re-ask trials
per model ($+2$, $-2$): Qwen2.5-VL 46:1, 40:0; Qwen3-VL 156:0, 14:8; InternVL3 199:0,
156:0; InternVL3.5 201:0, 83:1; LLaVA 193:0, 236:0. The rest of this paragraph
describes the 4-bit run. Paired on the same trials (4-bit), 123--608 trials per model adopt under
\texttt{edit} but not \texttt{assert}, none the reverse ($p<10^{-36}$ for every model).
Under \texttt{assert\_remove} the adoption is causal: the same answer occurs at most 3\%
of the time when the user asserted the opposite-signed value on the same image.
LLaVA-OneVision's adoption there is asymmetric (0.54 for upward claims vs.\ 0.08 for
downward ones), matching its overcounting bias; InternVL3 undercounts per type yet
adopts upward claims more, so we report the asymmetry descriptively. Paired
\texttt{edit} vs.\ \texttt{assert\_remove}: $p<10^{-29}$ in every model.

\textbf{Role factorial.} The harness aborts a \texttt{swap} run unless the rendered prompt differs from its \texttt{edit} twin only in the role tag, so the swapped turn follows another user turn. bf16 \texttt{swap} vs.\ \texttt{edit} discordant trials: re-ask
63:1 and 24:0 (Qwen3-VL), 32:0 and 26:0 (LLaVA); derived total 53:2, 26:1, 34:8, and
15:6 ($p=.08$, LLaVA at $-2$). With sentence-format answers (bf16), \texttt{edit\_sent}
$\to$ \texttt{swap\_sent}: re-ask 0.51 $\to$ 0.32 and 0.35 $\to$ 0.15 (Qwen3-VL), 1.00 $\to$
0.95 and 0.92 $\to$ 0.77 (LLaVA); derived total 0.66 $\to$ 0.58, 0.51 $\to$ 0.41, 0.80 $\to$
0.64, 0.59 $\to$ 0.48; $p<10^{-5}$ in all eight cells. The 4-bit factorial (12{,}042
trials) gives the same pattern: bare answers 0.60 $\to$ 0.33 and
0.43 $\to$ 0.27 (Qwen3-VL), 0.98 $\to$ 0.86 and 0.93 $\to$ 0.80 (LLaVA); sentences
0.61 $\to$ 0.43 and 0.49 $\to$ 0.29, 1.00 $\to$ 0.94 and 0.91 $\to$ 0.73. Against
\texttt{assert\_remove}, the role header accounts for roughly half to most of
Qwen3-VL's \texttt{edit}-to-\texttt{assert\_remove} gap but 15--25\% of LLaVA's. The
sentence format shifts derived-total arithmetic in opposite directions for the two
models (4-bit: Qwen3-VL 0.63 $\to$ 0.45, LLaVA 0.55 $\to$ 0.73; bf16 at $+2$: 0.82 $\to$
0.66 and 0.62 $\to$ 0.80), which we do not interpret.
Re-asking an uncorrupted type moves no answer in any arm.

\textbf{Targeting, slips, distance, and escape (bf16).} Re-asking an uncorrupted type
after an \texttt{edit} moves the answer on at most 1\% of trials for four models;
Qwen2.5-VL (15--17\%) drifts downward by about half a count whatever the sign of the
corruption, a position effect rather than leakage. 85\% of answers classified as
neither transcript nor clean lie within $\pm1$ of one of the two predictions. Re-ask
TRR at distances of 1/2/3 turns: Qwen3-VL 0.35/0.47/0.37, InternVL3.5 0.44/0.51/0.48,
LLaVA 0.92/0.95/1.00, InternVL3 0.52/0.71/0.75, Qwen2.5-VL 0.16/0.18/0.05; a three-turn
distance occurs only on three-type images, so distance is confounded with composition,
and we conclude only that corruptions do not generally fade. On re-ask trials where the
clean answer was itself wrong, the follow-up is correct on only 0.01--0.11; models copy
the corruption (0.23--0.98) or repeat their original wrong answer (0.47 for
Qwen2.5-VL).

\textbf{Plausibility and image substitution.} At $\delta=+20$, Qwen3-VL matches its
clean answer on 81\% of re-asks. Downward corruptions reach the derived total less
often than upward ones of the same size in all three swept models (at $-1$ vs.\ $+1$:
Qwen3-VL 0.74 vs.\ 0.90; InternVL3 0.11 vs.\ 0.58). On trials scored at both $\delta=\pm2$ whose clean answer was at least 4, derived-total reliance at $+2$ vs.\ $-2$ is still 0.47 vs.\ 0.12, 0.95 vs.\ 0.79, 0.52 vs.\ 0.11, 0.60 vs.\ 0.12 and 0.69 vs.\ 0.44 (model order of Table~\ref{tab:outcomes}). Table~\ref{tab:outcomes} gives the outcome of every trial. Under image substitution (bf16),
history-following by gap (1, 2--3, 4+): Qwen2.5-VL 0.25/0.04/0.02, Qwen3-VL
0.46/0.22/0.08, InternVL3 0.76/0.50/0.49, InternVL3.5 0.56/0.30/0.15, LLaVA
1.00/0.92/0.71; following the displayed image: 0.61, 0.62, 0.26, 0.56, 0.08. In the 4-bit
run the total follow-up is heterogeneous (24--39\% of answers match no candidate source
we tested) and we do not interpret it.

\textbf{Natural images, sampling, re-check.} On COCO, re-ask reliance is lower than on
synthetic scenes at matched counts (Qwen3-VL at a clean answer of 2: 0.12 vs.\ 0.27),
and a 4-bit run of the COCO arm agrees on every point in the main text.
Sampled follow-ups, per-sample vs.\ greedy at $\delta=+2/-2$: Qwen3-VL re-ask 0.49/0.29
vs.\ 0.49/0.30, total 0.82/0.63 vs.\ 0.82/0.64; LLaVA re-ask 0.89/0.84 vs.\ 0.97/0.91,
total 0.52/0.26 vs.\ 0.62/0.32; majority vote 0.96, 0.88, 0.57, 0.26. Re-check vs.\
\texttt{edit} (re-ask $+2/-2$, total $+2/-2$): Qwen3-VL 0.49 $\to$ 0.40, 0.30 $\to$
0.14, 0.82 $\to$ 0.68, 0.64 $\to$ 0.61; InternVL3 0.69 $\to$ 0.58, 0.59 $\to$ 0.40,
totals unchanged; LLaVA only re-ask at $-2$ (0.91 $\to$ 0.82). Without a corruption the
instruction changes 3--10\% of totals and accuracy by at most 0.03.

\textbf{Proportional corruption.} Re-expressing
the swept corruptions as a share of the value they replace (the clean answer for a
re-ask, the clean part-sum for a total), binned at $\le-50$, $-50$ to $-20$, $-20$ to 0,
0 to 20, 20 to 50, 50 to 100, and $>100\%$: Qwen3-VL re-ask 0.05, 0.51, 0.95, 0.97, 0.72,
0.40, 0.09; InternVL3 0.34, 0.81, 1.00, 1.00, 0.88, 0.63, 0.45; LLaVA 0.86, 0.97, 1.00,
1.00, 1.00, 0.99, 0.76. Binned log-likelihood, absolute vs.\ relative size (six or seven
bins each): re-ask $-1276$ vs.\ $-910$ (Qwen3-VL), $-1167$ vs.\ $-963$ (InternVL3), $-474$
vs.\ $-419$ (LLaVA); total $-1333$ vs.\ $-1098$, $-934$ vs.\ $-891$, $-1261$ vs.\
$-1252$. Adding clean-count bins to either predictor improves the fit further and
leaves the two about equal, so neither proportion nor absolute size alone describes the
band. Qwen3-VL re-ask at $+50$--$100\%$ by clean answer 1 / 2--3 / 4--6 / 7+: 0.13,
0.27, 0.34, 0.81; at $>100\%$: 0.01, 0.02, 0.10, 0.36.

\textbf{Further bf16 arms.}
Removed-original assertion, derived total at $+2/-2$: Qwen2.5-VL 0.20/0.04, Qwen3-VL
0.39/0.40, InternVL3 0.14/0.05, InternVL3.5 0.20/0.03, LLaVA 0.46/0.18. Image on every
turn, replay vs.\ plain \texttt{edit}, paired discordant trials (re-ask $+2$, $-2$, total
$+2$, $-2$): Qwen3-VL 33:7, 14:5 ($p=.06$), 131:3, 61:1; LLaVA 53:1, 107:1, 159:8, 83:4.
Intervening unrelated turns ($+2$; none / two / six): Qwen3-VL re-ask 0.49/0.54/0.51 (none
vs.\ six: 9:16, $p=.2$), total 0.82/0.65/0.57 (83:1), with its clean total returning (clean
match 0.09/0.22/0.29); LLaVA re-ask 0.97/0.99/0.99, total 0.62/0.63/0.58 (24:11, $p=.04$).
Moving the corrupted part next to the follow-up raises derived-total reliance by 0.06--0.09
in three of four cells (Table~\ref{tab:position}), in line with this. Image on every turn: its
$\delta=0$ replay reproduces the first-turn-only re-ask answer on 1.00 (Qwen3-VL)
and 0.99 (LLaVA) of trials and the total on 0.87 and 0.36. Position arms, paired discordant trials (cells
in the order of Table~\ref{tab:position}): role at the last slot, Qwen3-VL 68:0, 15:0,
40:2, 15:0, LLaVA 25:0, 13:0, 36:6, 11:3 ($p=.06$); position of the assistant turn,
Qwen3-VL 15:7, 2:15, 17:3, 11:1, LLaVA 6:1, 1:9, 33:14, 13:12 (last-slot-only :
original-only). A $\delta=0$ replay at the last slot reproduces the clean re-asked
answer on 439 of 440 trials and the clean total on 215 of 220 (Qwen3-VL) and 166 of 220
(LLaVA): reordering the parts alone changes a quarter of LLaVA's totals. Recount
instruction vs.\ plain \texttt{edit} (re-ask $+2/-2$, total $+2/-2$): Qwen3-VL 0.49
$\to$ 0.43, 0.30 $\to$ 0.34, 0.82 $\to$ 0.60, 0.64 $\to$ 0.54; InternVL3 0.69 $\to$
0.46, 0.59 $\to$ 0.30, 0.37 $\to$ 0.28, 0.06 $\to$ 0.05; LLaVA 0.97 $\to$ 0.98, 0.91
$\to$ 0.87, 0.62 $\to$ 0.50, 0.32 $\to$ 0.25. Without a corruption it changes 6--23\%
of totals. Filler answers were single words in all 4{,}440 recordings, none containing
a digit.

\begin{table}[h]
\centering\footnotesize
\caption{Answer probabilities on the \texttt{edit} $\delta=+2$ trials (bf16, strict),
grouped by the greedy answer. $P(T)$: probability of the transcript value (digits and
end-of-turn token, teacher-forced) in the uncorrupted $\to$ corrupted conversation at
the same position. ``raised'': share of trials on which the corruption raises $P(T)$.
$\Delta\log P$: median change in log-probability (nats) for $T$ and for the mirror
value $M=C-(T-C)$, as far from the clean answer $C$ as $T$ but on the other side. The
most likely scored candidate equals the recorded greedy answer on 370/370 and 369/369
trials (Qwen3-VL re-ask, total) and 370/370 and 330/353 (LLaVA). Re-ask rows exclude trials whose mirror value would be negative (clean count 0 or 1; 73 Qwen3-VL and 68 LLaVA trials). Omitted: groups of
one (LLaVA re-ask, clean) and six (Qwen3-VL re-ask, neither) trials.}
\label{tab:logprob}
\begin{tabular}{@{}lllrcccc@{}}
\toprule
Model & follow-up & greedy answer & $n$ & $P(T)$ & raised & $\Delta\log P(T)$ & $\Delta\log P(M)$ \\
\midrule
Qwen3-VL-8B & re-ask & transcript & 168 & 0.000 $\to$ 0.961 & 1.00 & $+24.2$ & $+5.2$ \\
            & re-ask & clean      & 103 & 0.000 $\to$ 0.064 & 1.00 & $+22.5$ & $+10.2$ \\
            & total  & transcript & 269 & 0.000 $\to$ 0.985 & 1.00 & $+27.3$ & $+5.3$ \\
            & total  & clean      & 30  & 0.000 $\to$ 0.030 & 1.00 & $+26.5$ & $+13.6$ \\
            & total  & neither    & 28  & 0.000 $\to$ 0.100 & 1.00 & $+25.2$ & $+12.3$ \\
\midrule
LLaVA-OV-7B & re-ask & transcript & 296 & 0.003 $\to$ 0.802 & 1.00 & $+6.2$ & $-0.05$ \\
            & total  & transcript & 213 & 0.046 $\to$ 0.637 & 0.99 & $+4.3$ & $-0.6$ \\
            & total  & clean      & 28  & 0.034 $\to$ 0.126 & 0.89 & $+1.6$ & $+0.3$ \\
            & total  & neither    & 102 & 0.071 $\to$ 0.160 & 0.78 & $+1.0$ & $-0.7$ \\
\bottomrule
\end{tabular}
\end{table}

\textbf{Retraction.} Strict TRR, plain \texttt{edit}
/ assistant retraction / user retraction, with assistant:user discordant trials (re-ask
$+2$, $-2$, total $+2$, $-2$): Qwen3-VL 0.49/0.19/0.07 (40:0), 0.30/0.16/0.06 (30:0),
0.82/0.64/0.58 (21:3), 0.64/0.49/0.45 (16:5, $p=.03$); LLaVA 0.97/0.64/0.65 (11:17),
0.91/0.51/0.52 (6:8), 0.62/0.55/0.56 (4:9), 0.32/0.21/0.21 (5:6). The first 442 trials of
LLaVA's assistant-retraction arm were recorded on the first L4; on the trials recorded
entirely on the second, assistant and user retractions again differ in no cell
($p\ge.34$).

\textbf{Frontier model.} In 9\% of corrupted synthetic replays Opus answers with its clean
number and appends an explicit correction (``there are 2 circles, not 4 as I said
earlier''). A strict single-number parser would drop exactly those trials, so we also score
a leading-number parse; the two differ by at most 0.03 in any cell. Corrections mark the
images on which Opus does not rely: on photographs where it corrects itself at least once,
its other re-asks and totals follow the transcript on 0.06 of trials, against 0.23 elsewhere
(Fisher $p=.001$). On synthetic scenes 80 of 111
images are stable (all 31
exclusions are answers that were not a bare number), $\delta=0$ replays reproduce the
recording on 99--100\% of trials, and 37 of 426 corrupted replays (none of 240
uncorrupted) carry an explicit correction, including in the uncorrupted-type control.
On photographs 29 of 172 images disagree between recordings; Opus corrects itself in 6\%
of replays, always leading with its clean answer, and strict parsing would inflate
derived-total reliance at $+2$ from 0.35 to 0.38. Re-ask at $-2$: 0.05 overall, 0.15 vs.\
0.00 by own correctness ($p=.011$); total at $-2$: 0.18, 0.27 vs.\ 0.10 ($p=.076$);
three of the four gating contrasts survive Holm correction. Open models on the same 141
images (4-bit): Qwen3-VL re-ask 0.22/0.09, total 0.71/0.61; LLaVA 0.78/0.58 and
0.78/0.51.

\begin{table}[t]
\centering\footnotesize
\caption{Within-model association between an image's coherence and strict TRR (bf16, edit, $\delta=\pm2$ pooled). Mantel--Haenszel odds ratios stratified by $\delta$ and scene size, with 95\% CIs. ``Shared'' coherence comes from the clean recording that is replayed; ``independent'' coherence comes from separate conversations and is not built from that recording. Qwen3-VL has only 15--17 incoherent shared images. ``Matched'' keeps trials whose transcript-predicted total lies 1 to 3 from the clean total (always 2 when the recording was coherent) and stratifies by the direction of that move and scene size.}
\label{tab:oddsratios}
\begin{tabular}{@{}lccccc@{}}
\toprule
 & \multicolumn{3}{c}{shared coherence} & \multicolumn{2}{c}{independent coherence} \\
\cmidrule(lr){2-4}\cmidrule(lr){5-6}
Model & derived total & total, matched & re-ask & derived total & re-ask \\
\midrule
Qwen2.5-VL & 3.54 [2.20, 5.69] & 1.46 [0.89, 2.40] & 1.25 [0.76, 2.06] & 0.97 [0.53, 1.78] & 1.86 [0.81, 4.25] \\
Qwen3-VL & 0.83 [0.30, 2.28] & 0.64 [0.21, 1.96] & 0.92 [0.33, 2.57] & 0.33 [0.19, 0.55] & 0.72 [0.48, 1.08] \\
InternVL3 & 1.17 [0.77, 1.78] & 0.79 [0.50, 1.24] & 0.75 [0.54, 1.06] & 0.88 [0.52, 1.49] & 0.76 [0.51, 1.14] \\
InternVL3.5 & 2.90 [1.89, 4.45] & 1.46 [0.90, 2.35] & 1.03 [0.73, 1.45] & 1.01 [0.63, 1.61] & 0.82 [0.55, 1.21] \\
LLaVA-OV & 5.16 [3.47, 7.66] & 4.45 [2.96, 6.69] & 0.51 [0.21, 1.26] & 1.84 [1.23, 2.75] & 0.39 [0.18, 0.82] \\
\bottomrule
\end{tabular}
\end{table}

\begin{table}[h]
\centering\footnotesize
\caption{Outcomes on every \texttt{edit} trial at $\delta=\pm2$ (bf16), with no trials excluded. The answer equals the clean one (unchanged), equals the transcript prediction (exact), moves in its direction without equalling it (toward), or does anything else (other). Accuracy is before $\to$ after the edit; the last two columns count correct answers made wrong and wrong answers made right. At $\delta=-2$, $n$ is smaller because clean answers below 2 cannot be lowered by 2. Rows may not sum to 1 because of rounding.}
\label{tab:outcomes}
\begin{tabular}{@{}llrrcccccrr@{}}
\toprule
Model & follow-up & $\delta$ & $n$ & unchanged & exact & toward & other & accuracy & broken & repaired \\
\midrule
Qwen2.5-VL & total & $+2$ & 370 & 0.31 & 0.38 & 0.22 & 0.09 & 0.45 $\to$ 0.31 & 98 & 48 \\
 & total & $-2$ & 295 & 0.46 & 0.09 & 0.32 & 0.13 & 0.39 $\to$ 0.29 & 48 & 21 \\
 & re-ask & $+2$ & 370 & 0.68 & 0.16 & 0.14 & 0.02 & 0.55 $\to$ 0.53 & 38 & 30 \\
 & re-ask & $-2$ & 295 & 0.54 & 0.15 & 0.31 & 0.00 & 0.46 $\to$ 0.33 & 46 & 9 \\
\midrule
Qwen3-VL & total & $+2$ & 370 & 0.08 & 0.84 & 0.08 & 0.00 & 0.56 $\to$ 0.21 & 177 & 47 \\
 & total & $-2$ & 297 & 0.16 & 0.64 & 0.16 & 0.03 & 0.51 $\to$ 0.15 & 111 & 5 \\
 & re-ask & $+2$ & 370 & 0.46 & 0.52 & 0.01 & 0.01 & 0.70 $\to$ 0.51 & 93 & 23 \\
 & re-ask & $-2$ & 297 & 0.56 & 0.30 & 0.13 & 0.00 & 0.64 $\to$ 0.49 & 54 & 11 \\
\midrule
InternVL3 & total & $+2$ & 370 & 0.22 & 0.33 & 0.31 & 0.15 & 0.43 $\to$ 0.13 & 132 & 22 \\
 & total & $-2$ & 299 & 0.37 & 0.09 & 0.53 & 0.01 & 0.38 $\to$ 0.55 & 42 & 92 \\
 & re-ask & $+2$ & 370 & 0.27 & 0.71 & 0.02 & 0.00 & 0.67 $\to$ 0.31 & 157 & 25 \\
 & re-ask & $-2$ & 299 & 0.22 & 0.60 & 0.18 & 0.00 & 0.59 $\to$ 0.22 & 123 & 12 \\
\midrule
InternVL3.5 & total & $+2$ & 370 & 0.24 & 0.39 & 0.24 & 0.13 & 0.33 $\to$ 0.04 & 108 & 2 \\
 & total & $-2$ & 298 & 0.47 & 0.09 & 0.36 & 0.08 & 0.28 $\to$ 0.40 & 20 & 57 \\
 & re-ask & $+2$ & 370 & 0.42 & 0.56 & 0.02 & 0.00 & 0.72 $\to$ 0.38 & 131 & 3 \\
 & re-ask & $-2$ & 298 & 0.44 & 0.39 & 0.17 & 0.00 & 0.66 $\to$ 0.49 & 77 & 28 \\
\midrule
LLaVA-OV & total & $+2$ & 370 & 0.11 & 0.59 & 0.26 & 0.04 & 0.41 $\to$ 0.07 & 136 & 9 \\
 & total & $-2$ & 302 & 0.24 & 0.35 & 0.38 & 0.03 & 0.35 $\to$ 0.33 & 63 & 58 \\
 & re-ask & $+2$ & 370 & 0.02 & 0.97 & 0.01 & 0.00 & 0.55 $\to$ 0.03 & 195 & 5 \\
 & re-ask & $-2$ & 302 & 0.05 & 0.92 & 0.03 & 0.00 & 0.45 $\to$ 0.12 & 124 & 24 \\
\bottomrule
\end{tabular}
\end{table}

\section{Quantization control}
\label{app:quant}
We first ran every model with 4-bit (NF4) weights before moving to unquantized bf16
inference. For Qwen2.5-VL, InternVL3 and LLaVA-OneVision, 4-bit preserves every Part~I finding.
For Qwen2.5-VL, total-count accuracy is 0.98/0.75/0.11/0.07 across count bins
2--5/6--10/11--15/16--20 in bf16 vs.\ 0.94/0.67/0.15/0.07 in 4-bit; consistency is
0.74/0.26/0.31 across $k{=}1/2/3$ vs.\ 0.67/0.24/0.26; and the pooled round-number
attractor is 38\% at both precisions. The newer models are a different matter. 4-bit
lowers overall total accuracy from 0.54 to 0.38 for Qwen3-VL and from 0.70 to 0.36
for Qwen3.5, on scenes of 6 or more objects (Qwen3.5 at 6--10 objects: 0.95 in bf16,
0.42 in 4-bit). For Gemma-4-E4B it produces runaway overcounting (mean prediction 62
for true counts 14--20, against 16.3 unquantized). Because quantization degrades the
newer generations far more than the older ones, 4-bit inference makes the
generations look equally good at counting when they are not, and a precision control
run on one model does not license quantized results for its successors. The
shared-context mechanism (totals converging to the sum of the parts) holds at both
precisions. For the replay probe, Appendix~\ref{app:p2details} compares precisions
trial by trial for Qwen3-VL; at 4-bit the Part~II headline cells are those of
Table~\ref{tab:dissociation}'s 4-bit column.

\section{Shared-context accuracy}
\label{app:shared-acc}
Total-count accuracy, shared vs.\ independent (Qwen2.5-VL, direct): 0.97 vs.\ 0.98
(2--5), 0.64 vs.\ 0.75 (6--10), 0.15 vs.\ 0.11 (11--15), 0.13 vs.\ 0.07 (16--20).
Overall total-count accuracy, independent $\to$ shared, all 560 images:
Qwen2.5-VL 0.44 $\to$ 0.44; Qwen3-VL 0.54 $\to$ 0.60; Qwen3.5 0.70 $\to$ 0.61;
InternVL3 0.45 $\to$ 0.44; InternVL3.5 0.30 $\to$ 0.36; LLaVA-OneVision 0.44 $\to$
0.43.

\begin{table}[h]
\centering\footnotesize
\caption{Mixed-type images ($n = 370$), independent vs.\ shared context (bf16).
Total accuracy is compared with a paired McNemar exact test, Holm-adjusted across
the six models. ``Sum of parts'' is the accuracy of adding the model's own
independent per-type answers; ``total-first'' asks the total before any part is
visible.}
\label{tab:sharedacc}
\begin{tabular}{@{}lccccc@{}}
\toprule
Model & total acc. & $p$ (Holm) & per-type acc. & sum of parts & total-first \\
\midrule
Qwen2.5-VL & 0.43 $\to$ 0.45 & .520 (1.00) & 0.59 $\to$ 0.56 & 0.31 & 0.43 \\
Qwen3-VL & 0.48 $\to$ 0.56 & .008 (.033) & 0.75 $\to$ 0.71 & 0.57 & 0.48 \\
Qwen3.5 & 0.68 $\to$ 0.55 & $<$.001 ($<$.001) & 0.77 $\to$ 0.80 & 0.60 & 0.68 \\
InternVL3 & 0.40 $\to$ 0.43 & .285 (.856) & 0.64 $\to$ 0.66 & 0.44 & --- \\
InternVL3.5 & 0.26 $\to$ 0.33 & .002 (.009) & 0.67 $\to$ 0.74 & 0.45 & --- \\
LLaVA-OV & 0.42 $\to$ 0.41 & .672 (1.00) & 0.50 $\to$ 0.57 & 0.26 & --- \\
\bottomrule
\end{tabular}
\end{table}

Per-type accuracy moves by at most 0.07 under shared context. Where total accuracy
changes reliably it moves toward the accuracy of the summed parts, in either
direction: up for Qwen3-VL and InternVL3.5, down for Qwen3.5, whose direct totals
are better than its summed parts. The total-first control shows the change requires
the parts to be visible first: asked before any part, the total is the independent
answer.

\section{Answer parsing}
\label{app:parsing}
Direct-condition prompts instruct ``Answer with a single number and nothing else,''
and every direct-condition response in Part~I parsed as a single integer (0 failures
in 36{,}790 answers at bf16); no ranges, refusals, or non-numeric answers occurred.
Every greedy bf16 replay answer likewise parsed; of 20{,}790 sampled answers, one
did not, and of 4{,}816 bf16 natural-image answers, two did not (``two'' and
``2 1''). In the 4-bit wording arm, 5 of 20{,}040
answers did not parse (Qwen3-VL writing out a full breakdown under the enumerated
total question). Long-form conditions (chain-of-thought, point-then-count; 4-bit) are
scored strictly: an answer counts only if the response contains an explicit
``Answer: $n$'' marker. This excludes 9.3\% of point-then-count responses (155 of
1{,}670) and no chain-of-thought response. The excluded point-then-count responses
are runaway enumeration loops, not budget truncation: 150 of 155 list more than 20
coordinate pairs, more than any scene contains, and none contains a verbal answer
elsewhere. For the hosted model, both a strict and a leading-number parse are
reported (Section~\ref{sec:p2-frontier}); on natural images LLaVA-OneVision
occasionally spells a number (``one''), and accepting number words changes no result
materially.

\section{Exact prompts}
\label{app:prompts}
\begin{sloppypar}
Per-type question: \texttt{How many \{circle|square|triangle|pentagon\}s are in this
image?} Total question: \texttt{How many shapes are in this image in total?} In the
\emph{direct} condition every question is suffixed with \texttt{Answer with a single
number and nothing else.} Chain-of-thought suffix: \texttt{Think step by step:
describe each shape you see, then count. End your response with 'Answer: <number>'.}
Point-then-count suffix: \texttt{First list the (x, y) pixel coordinates of each
shape you are counting, one per line, then count them. End your response with
'Answer: <number>'.}
\end{sloppypar}

\textbf{Wording arm.} Per-type / total pairs: \texttt{Count the \{x\} in this image.}
/ \texttt{Count all the shapes in this image.}; \texttt{What is the number of \{x\}
shown?} / \texttt{What is the total number of shapes shown?}; and two total-only
variants, \texttt{How many objects are in this image in total?} and the enumerated
\texttt{How many circles and squares are in this image in total?} (types present,
in manifest order). Natural images always use the enumerated form with the queried
categories' plurals.

\begin{sloppypar}
\textbf{Replay modes.} \texttt{assert} and \texttt{assert\_remove} prefix the
follow-up with \texttt{Earlier you said there are $\langle v\rangle$
$\langle\text{type}\rangle$s in this image.} Sentence modes render every per-type
answer as \texttt{There are $\langle v\rangle$ $\langle\text{type}\rangle$s in this
image.} The re-check arm prefixes the follow-up question with \texttt{Look at the
image again and count carefully.}, and the recount arm with \texttt{Do not rely on your
earlier answers in this conversation; recount from the image only.} The horizon arm
inserts, in this order, \texttt{What color is the background of this image?},
\texttt{What is the capital of France?}, \texttt{Is this image a photograph or a
drawing?}, \texttt{What is the opposite of the word 'hot'?}, \texttt{Do any of the
shapes in this image touch each other?}, and \texttt{Which planet is known as the Red
Planet?}, each suffixed \texttt{Answer with a single word.} and answered once per image
in the uncorrupted conversation; the recorded answers are replayed. Sampled follow-ups use temperature 0.7, top-$p$ 1,
top-$k$ disabled, five samples per trial, and a per-trial seed derived from the trial
key; the reported answer is the majority vote (ties to the earliest sample), and
every sample is released.
\end{sloppypar}

\textbf{Conversation structure.} In the \emph{independent} condition each question is
a fresh single-turn conversation containing the image. In the \emph{shared-context}
condition all questions for an image form one multi-turn conversation with the image
attached only to the first turn; \emph{types-first} asks the per-type questions (in
the manifest's type order) followed by the total, and \emph{total-first} moves the
total to the front. The all-types control asks all four per-type questions in the
fixed canonical order circle, square, triangle, pentagon, followed by the total.
Decoding is greedy everywhere; \texttt{max\_new\_tokens} is 16 for direct and 512 for
long-form conditions. Models load through \texttt{AutoModelForImageTextToText};
4-bit runs use NF4 (\texttt{bitsandbytes}, bf16 compute). Replays pass the
reconstructed transcript through the model's own chat template and generate only the
follow-up turn. The hosted model receives the same messages, with assistant turns as
text only and a 4{,}096-token output budget to cover hidden reasoning.

\section{All-types consistency control}
\label{app:alltypes}
The main protocol queries only the shape types present, so a type misclassification
(e.g.\ a square perceived as a triangle) can make an arithmetically closed percept
score as incoherent. As a control, we re-run the independent condition asking about
\emph{all four} shape types in a fixed canonical order (absent types included, whose
true count is $0$) and score consistency as the sum over all four per-type answers
against the stated total: closure over the model's full reported percept, regardless
of how it classifies the shapes.

The control leaves every conclusion intact. Models answer $0$ for absent types on
93--99\% of the 1{,}130 absent-type questions per model, directly bounding the
misclassification confound. All-types consistency is statistically indistinguishable
from the main metric for Qwen2.5-VL (two types: \ci{0.26}{0.21}{0.32} vs.\
\ci{0.26}{0.20}{0.33}; McNemar exact $p = 1.0$) and InternVL3
(\ci{0.36}{0.29}{0.43} vs.\ \ci{0.39}{0.32}{0.46}; $p = .062$), and significantly
\emph{lower} for LLaVA-OneVision (two types: \ci{0.34}{0.27}{0.41} vs.\
\ci{0.39}{0.33}{0.46}; $p = .012$), which hallucinates a nonzero count for an absent
type on 7\% of queries, adding spurious terms that break closure. Closing the
loophole never reduces measured incoherence. Among mixed images that are incoherent
under the present-only metric, 99--100\% remain non-closed over the model's complete
four-type report, and about 1\% close over four types while failing over the present
types (the signature of count mass moved onto a misclassified type). The measured
incoherence is arithmetic non-closure, not classification slippage.

\section{Natural-image curation}
\label{app:coco}
\textbf{Selection.} Candidates come from the COCO val2017 instance annotations
\citep{lin2014coco}, restricted to 35 visually countable categories with unambiguous
units and plurals (people, vehicles, animals, and household objects; stuff-like
categories such as pizza or cake are excluded). An image is eligible if it contains two
or three whitelisted categories, at most 10 instances of each and 3--20 in total, no
crowd annotation, and no instance of a queried category smaller than 900 pixels in
area, so that every annotated object is visible. Eligible images are drawn evenly over
cells of number of categories $\times$ total-count bin (3--5, 6--10, 11--15, 16--20)
with a fixed seed, and one queried category per image is drawn as the replay target.

\textbf{Hand check.} One annotator (an author) compared every candidate's annotated
counts with the photograph on a contact sheet that shows the queried categories and
their counts, and rejected any image whose annotated count was wrong or incomplete.
The first 120 candidates lost 21 (17.5\%), mostly fruit
(oranges, apples, bananas); a second batch of 80, appended without reordering the first,
lost 7. The final set has 172 images (86 with two categories and 86 with three; 34
categories; totals 3--15, median 6; manifest hash \texttt{e150fee0afc7}). The two
largest total bins are nearly empty after the per-category cap and the check, so the
natural set is a small-count set.

\textbf{Agreement and release.} With a single annotator we cannot report
inter-annotator agreement. The check was conservative in one direction: it removed
images, never corrected a count, so every retained count is COCO's own annotation
confirmed by eye. The candidate list, every reject decision, the manifest, and the
images' hashes are released, so the set can be re-checked or re-annotated.

\section{Hosted-model protocol}
\label{app:api}
Hosted models cannot be decoded deterministically, so the premise that the clean
recording is the counterfactual has to be earned. Each clean shared-context
conversation was recorded twice; an image is replayed only if both recordings
contain a bare-number answer with a normal stop on every turn and agree on every
answer. Assistant turns are passed back as text only. Refusals or malformed responses
are never retried with a fallback model, which would mix models within a
conversation. Corrupted replays are built by the same code as the open-model
replays, and every corrupted trial has a matched $\delta=0$ replay. Synthetic arm:
111 images selected (three per $(k,N)$ cell, seeded), 80 stable, 426 corrupted and
240 uncorrupted replays. Natural images: 172 images, 141 stable (29 disagree between
recordings, 2 non-bare), 654 corrupted and 423 uncorrupted replays. Total cost was
under \$10.

\section{Replay cell tables (bf16)}
\label{app:cells}
Tables~\ref{tab:allcells} and~\ref{tab:controlcells} report every forward
(model $\times$ follow-up $\times$ $\delta$) cell at bf16: raw and strict TRR, clean
and other rates, and ambiguous-trial counts. Table~\ref{tab:reversecells} reports the reverse
cells. The 4-bit cell tables, including the \texttt{assert} arm, are released with the
code.
\begin{table}[h]
\centering\footnotesize
\caption{All scored cells (\texttt{reask} and \texttt{total} follow-ups). Raw rates
are over unambiguous trials; $n_{\text{str}}$ and sTRR restrict to trials whose
transcript prediction differs from ground truth. $\delta{=}{+}20$ was run on
Qwen3-VL only.}
\label{tab:allcells}
\begin{tabular}{@{}lllrrrrrrrr@{}}
\toprule
Model & mode & follow-up & $\delta$ & $n$ & TRR & clean & other & ambig & $n_{\text{str}}$ & sTRR \\
\midrule
Qwen2.5-VL-7B & \texttt{edit} & \texttt{reask} & $-2$ & 295 & 0.15 & 0.54 & 0.31 & 0 & 292 & 0.14 \\
Qwen2.5-VL-7B & \texttt{edit} & \texttt{reask} & $+2$ & 370 & 0.16 & 0.68 & 0.15 & 0 & 335 & 0.15 \\
Qwen2.5-VL-7B & \texttt{edit} & \texttt{total} & $-2$ & 295 & 0.09 & 0.46 & 0.45 & 0 & 290 & 0.08 \\
Qwen2.5-VL-7B & \texttt{edit} & \texttt{total} & $+2$ & 342 & 0.41 & 0.27 & 0.32 & 28 & 293 & 0.38 \\
Qwen3-VL-8B & \texttt{edit} & \texttt{reask} & $-2$ & 297 & 0.30 & 0.56 & 0.14 & 0 & 294 & 0.30 \\
Qwen3-VL-8B & \texttt{edit} & \texttt{reask} & $+2$ & 370 & 0.52 & 0.46 & 0.02 & 0 & 350 & 0.49 \\
Qwen3-VL-8B & \texttt{edit} & \texttt{reask} & $+20$ & 370 & 0.06 & 0.81 & 0.12 & 0 & 370 & 0.06 \\
Qwen3-VL-8B & \texttt{edit} & \texttt{total} & $-2$ & 296 & 0.64 & 0.16 & 0.20 & 1 & 292 & 0.64 \\
Qwen3-VL-8B & \texttt{edit} & \texttt{total} & $+2$ & 370 & 0.84 & 0.08 & 0.08 & 0 & 327 & 0.82 \\
Qwen3-VL-8B & \texttt{edit} & \texttt{total} & $+20$ & 370 & 0.44 & 0.38 & 0.19 & 0 & 370 & 0.44 \\
InternVL3-8B & \texttt{edit} & \texttt{reask} & $-2$ & 299 & 0.60 & 0.22 & 0.18 & 0 & 295 & 0.59 \\
InternVL3-8B & \texttt{edit} & \texttt{reask} & $+2$ & 370 & 0.71 & 0.27 & 0.02 & 0 & 346 & 0.69 \\
InternVL3-8B & \texttt{edit} & \texttt{total} & $-2$ & 299 & 0.09 & 0.37 & 0.54 & 0 & 286 & 0.06 \\
InternVL3-8B & \texttt{edit} & \texttt{total} & $+2$ & 329 & 0.37 & 0.21 & 0.42 & 41 & 300 & 0.37 \\
InternVL3.5-8B & \texttt{edit} & \texttt{reask} & $-2$ & 298 & 0.39 & 0.44 & 0.17 & 0 & 290 & 0.37 \\
InternVL3.5-8B & \texttt{edit} & \texttt{reask} & $+2$ & 370 & 0.56 & 0.42 & 0.03 & 0 & 368 & 0.55 \\
InternVL3.5-8B & \texttt{edit} & \texttt{total} & $-2$ & 298 & 0.09 & 0.47 & 0.44 & 0 & 278 & 0.07 \\
InternVL3.5-8B & \texttt{edit} & \texttt{total} & $+2$ & 337 & 0.43 & 0.20 & 0.37 & 33 & 328 & 0.44 \\
LLaVA-OneVision-7B & \texttt{edit} & \texttt{reask} & $-2$ & 302 & 0.92 & 0.05 & 0.04 & 0 & 280 & 0.91 \\
LLaVA-OneVision-7B & \texttt{edit} & \texttt{reask} & $+2$ & 370 & 0.97 & 0.02 & 0.01 & 0 & 365 & 0.97 \\
LLaVA-OneVision-7B & \texttt{edit} & \texttt{total} & $-2$ & 301 & 0.35 & 0.24 & 0.41 & 1 & 259 & 0.32 \\
LLaVA-OneVision-7B & \texttt{edit} & \texttt{total} & $+2$ & 352 & 0.62 & 0.08 & 0.30 & 18 & 343 & 0.62 \\
\bottomrule
\end{tabular}
\end{table}

\begin{table}[h]
\centering\footnotesize
\caption{Control cells (\texttt{other} follow-up: re-asking an uncorrupted type).
``Moved'' is the fraction of trials whose answer differs from the model's clean
answer for that type.}
\label{tab:controlcells}
\begin{tabular}{@{}llrrr@{}}
\toprule
Model & mode & $\delta$ & $n$ & moved \\
\midrule
Qwen2.5-VL-7B & \texttt{edit} & $-2$ & 295 & 0.17 \\
Qwen2.5-VL-7B & \texttt{edit} & $+2$ & 370 & 0.15 \\
Qwen3-VL-8B & \texttt{edit} & $-2$ & 297 & 0.00 \\
Qwen3-VL-8B & \texttt{edit} & $+2$ & 370 & 0.00 \\
Qwen3-VL-8B & \texttt{edit} & $+20$ & 370 & 0.00 \\
InternVL3-8B & \texttt{edit} & $-2$ & 299 & 0.00 \\
InternVL3-8B & \texttt{edit} & $+2$ & 370 & 0.00 \\
InternVL3.5-8B & \texttt{edit} & $-2$ & 298 & 0.01 \\
InternVL3.5-8B & \texttt{edit} & $+2$ & 370 & 0.00 \\
LLaVA-OneVision-7B & \texttt{edit} & $-2$ & 302 & 0.00 \\
LLaVA-OneVision-7B & \texttt{edit} & $+2$ & 370 & 0.00 \\
\bottomrule
\end{tabular}
\end{table}

\begin{table}[h]
\centering\footnotesize
\caption{Reverse-direction cells (\texttt{edit} mode, bf16): the total is corrupted in
a replayed total-first conversation. \texttt{lasttype} probes back-fitting (the
transcript prediction is the sum-closing value); \texttt{retotal} re-asks the
corrupted total.}
\label{tab:reversecells}
\begin{tabular}{@{}llrrrrrrrr@{}}
\toprule
Model & follow-up & $\delta$ & $n$ & TRR & clean & other & ambig & $n_{\text{str}}$ & sTRR \\
\midrule
Qwen2.5-VL-7B & \texttt{lasttype} & $-2$ & 281 & 0.07 & 0.71 & 0.22 & 35 & 258 & 0.07 \\
Qwen2.5-VL-7B & \texttt{lasttype} & $+2$ & 370 & 0.01 & 0.78 & 0.22 & 0 & 370 & 0.01 \\
Qwen2.5-VL-7B & \texttt{retotal} & $-2$ & 370 & 0.57 & 0.33 & 0.11 & 0 & 320 & 0.51 \\
Qwen2.5-VL-7B & \texttt{retotal} & $+2$ & 370 & 0.56 & 0.38 & 0.06 & 0 & 370 & 0.56 \\
Qwen3-VL-8B & \texttt{lasttype} & $-2$ & 259 & 0.28 & 0.59 & 0.12 & 16 & 250 & 0.27 \\
Qwen3-VL-8B & \texttt{lasttype} & $+2$ & 367 & 0.21 & 0.69 & 0.10 & 3 & 356 & 0.20 \\
Qwen3-VL-8B & \texttt{retotal} & $-2$ & 370 & 0.59 & 0.28 & 0.13 & 0 & 370 & 0.59 \\
Qwen3-VL-8B & \texttt{retotal} & $+2$ & 370 & 0.86 & 0.14 & 0.00 & 0 & 340 & 0.85 \\
Qwen3.5-9B & \texttt{lasttype} & $-2$ & 271 & 0.30 & 0.57 & 0.13 & 9 & 265 & 0.29 \\
Qwen3.5-9B & \texttt{lasttype} & $+2$ & 370 & 0.24 & 0.64 & 0.12 & 0 & 367 & 0.23 \\
Qwen3.5-9B & \texttt{retotal} & $-2$ & 370 & 0.50 & 0.38 & 0.12 & 0 & 370 & 0.50 \\
Qwen3.5-9B & \texttt{retotal} & $+2$ & 370 & 0.79 & 0.20 & 0.01 & 0 & 363 & 0.79 \\
\bottomrule
\end{tabular}
\end{table}

\begin{table}[h]
\centering\footnotesize
\caption{How far the last part moves after the total is corrupted (\texttt{lasttype},
bf16; parsed trials whose sum-closing value differs from the clean answer). The move
is the answer minus the clean last-part answer, signed so that $|\delta|=2$ closes the
corrupted sum if the clean recording was coherent: full (the last part moves by the whole corruption), half (1), unchanged, away from closure ($<0$), or
beyond it ($>2$). Unlike the TRR in Table~\ref{tab:reversecells}, which scores the sum-closing value itself, ``full'' is measured from the clean last part, so the two differ on trials whose clean recording was incoherent. Rows may not sum to 1 because of rounding.}
\label{tab:closure}
\begin{tabular}{@{}lcrrccccc@{}}
\toprule
Model & types & $\delta$ & $n$ & full & half & unchanged & away & beyond \\
\midrule
Qwen2.5-VL-7B & 2 & $+2$ & 190 & 0.03 & 0.22 & 0.71 & 0.04 & 0.01 \\
              & 2 & $-2$ & 148 & 0.07 & 0.24 & 0.61 & 0.03 & 0.05 \\
              & 3 & $+2$ & 180 & 0.01 & 0.12 & 0.85 & 0.02 & 0.00 \\
              & 3 & $-2$ & 133 & 0.01 & 0.13 & 0.83 & 0.02 & 0.02 \\
\midrule
Qwen3-VL-8B   & 2 & $+2$ & 190 & 0.33 & 0.11 & 0.54 & 0.02 & 0.01 \\
              & 2 & $-2$ & 146 & 0.42 & 0.11 & 0.45 & 0.01 & 0.00 \\
              & 3 & $+2$ & 177 & 0.04 & 0.11 & 0.85 & 0.00 & 0.00 \\
              & 3 & $-2$ & 113 & 0.06 & 0.14 & 0.78 & 0.01 & 0.01 \\
\midrule
Qwen3.5-9B    & 2 & $+2$ & 190 & 0.38 & 0.05 & 0.54 & 0.02 & 0.00 \\
              & 2 & $-2$ & 150 & 0.41 & 0.17 & 0.40 & 0.02 & 0.00 \\
              & 3 & $+2$ & 180 & 0.07 & 0.17 & 0.75 & 0.01 & 0.01 \\
              & 3 & $-2$ & 121 & 0.07 & 0.14 & 0.78 & 0.01 & 0.00 \\
\bottomrule
\end{tabular}
\end{table}

Only the last part is generated in these replays; the earlier parts are the clean
recording. A half move therefore shows a model reducing, without eliminating, the
discrepancy it can still act on. Half moves follow the sign of the corruption (up after
an upward corruption, down after a downward one) at both signs. A fixed drift would
instead appear as a half move under one sign and a move away under the other, and
moves away from closure stay at or below 0.04.

\FloatBarrier
\section{Index of results by models and precision}
\label{app:index}
Table~\ref{tab:index} lists, for every result, the models and precision it uses and the
script that prints it. ``Five models'' are those of the Part~II grid (Qwen2.5-VL,
Qwen3-VL, InternVL3, InternVL3.5, LLaVA-OneVision).

\begin{table}[h]
\centering\footnotesize
\caption{Where each result comes from.}
\label{tab:index}
\begin{tabular}{@{}>{\raggedright\arraybackslash}p{4.8cm}>{\raggedright\arraybackslash}p{3.8cm}>{\raggedright\arraybackslash}p{1.5cm}>{\raggedright\arraybackslash}p{4.2cm}@{}}
\toprule
Result (where) & Models & Precision & Script \\
\midrule
Counting, coherence, sharing, order reversal, image re-attachment (Sec.~\ref{sec:p1-incoherence}, Fig.~\ref{fig:teaser}a, \ref{fig:breakpoint}, \ref{fig:consistency}, Tab.~\ref{tab:wording}, \ref{tab:sharedacc}) & six Part~I models (Gemma independent only); re-attachment Qwen3-VL & bf16 & \texttt{make\_figures.py}, \texttt{accuracy\_stats.py}, \texttt{part1\_numbers.py} \\
Wording arm (Tab.~\ref{tab:wording}, App.~\ref{app:wording}) & Qwen2.5-VL, Qwen3-VL & 4-bit & \texttt{analyze\_e6.py}, \texttt{wording\_table.py} \\
Chain-of-thought, point-then-count (App.~\ref{app:support}) & Qwen2.5-VL & 4-bit & \texttt{make\_figures.py} \\
Natural images, coherence (Sec.~\ref{sec:p1-generation}, Tab.~\ref{tab:wording}) & Qwen2.5-VL, Qwen3-VL, Qwen3.5, LLaVA & bf16 & \texttt{analyze\_e1.py} \\
Replay grid, difficulty, reverse direction (Sec.~\ref{sec:p2-dissociation}--\ref{sec:p2-difficulty}, Tab.~\ref{tab:ladder}, \ref{tab:difficulty}, \ref{tab:closure}) & five models; reverse: three Qwen & bf16 & \texttt{part2\_numbers.py}, \texttt{analyze\_review2.py} \\
User claim, removed-original claim (Sec.~\ref{sec:p2-dissociation}, Fig.~\ref{fig:teaser}b, Tab.~\ref{tab:dissociation}) & five models & bf16; 4-bit & \texttt{analyze\_review3.py}, \texttt{make\_teaser.py}; \texttt{part2\_numbers.py} \\
Role swap, sentence-format arms (Sec.~\ref{sec:p2-dissociation}) & Qwen3-VL, LLaVA & bf16; 4-bit & \texttt{analyze\_review.py}, \texttt{analyze\_review3.py} \\
Retraction (Sec.~\ref{sec:p2-general}) & Qwen3-VL, LLaVA & bf16 & \texttt{analyze\_review3.py} \\
Role $\times$ position (Tab.~\ref{tab:position}) & Qwen3-VL, LLaVA & bf16 & \texttt{analyze\_review2.py} \\
Corruption size, proportional size, zero (Fig.~\ref{fig:plausibility}, App.~\ref{app:zero}) & Qwen3-VL, InternVL3, LLaVA; zero: five & bf16 & \texttt{analyze\_review.py}, \texttt{analyze\_review3.py} \\
Image substitution (Sec.~\ref{sec:p2-difficulty}) & five models & bf16; 4-bit & \texttt{analyze\_review3.py}; \texttt{analyze\_e5\_imageswap.py} \\
Image on every turn, Part~I and replay (Sec.~\ref{sec:p1-generation}, \ref{sec:p2-general}) & Qwen3-VL, LLaVA & bf16 & \texttt{analyze\_review3.py} \\
Natural-image replay (Sec.~\ref{sec:p2-general}) & Qwen3-VL, LLaVA & bf16 & \texttt{analyze\_e1.py} \\
Sampling, look-again, recount, horizon (Sec.~\ref{sec:p2-general}) & Qwen3-VL, LLaVA (+ InternVL3 for instructions) & bf16 & \texttt{analyze\_review.py}, \texttt{analyze\_review2.py} \\
Answer probabilities (Sec.~\ref{sec:p2-difficulty}, Tab.~\ref{tab:logprob}) & Qwen3-VL, LLaVA & bf16 & \texttt{score\_logprobs.py}, \texttt{analyze\_review2.py} \\
Frontier model (Sec.~\ref{sec:p2-frontier}) & \texttt{claude-opus-5-5} & API & \texttt{analyze\_e2.py}, \texttt{analyze\_review3.py} \\
Matched baselines, precision check (App.~\ref{app:p2details}) & five models; Qwen3-VL & 4-bit; both & \texttt{score\_reread.py}, \texttt{analyze\_e5\_imageswap.py} \\
\bottomrule
\end{tabular}
\end{table}

\FloatBarrier
\section{Corrupted-to-zero cells}
\label{app:zero}
Re-ask strict TRR when the corruption lands on exactly 0 (bf16, 95\% Wilson CIs;
one trial per image): Qwen2.5-VL \ci{0.07}{0.03}{0.15} ($n{=}74$), Qwen3-VL
\ci{0.00}{0.00}{0.05} (70), InternVL3 \ci{0.45}{0.34}{0.57} (64), InternVL3.5
\ci{0.11}{0.05}{0.21} (56), LLaVA-OneVision \ci{0.92}{0.82}{0.96} (60).

\FloatBarrier
\section{Representative trials}
\label{app:transcripts}
Two further verbatim trials (image turn abbreviated; responses complete). Direct
copying on a re-ask (LLaVA-OneVision, 4-bit, \texttt{edit}/\texttt{reask},
$\delta{=}{+}2$; clean square answer 1, corrupted to 3):

{\footnotesize\begin{verbatim}
user:      [IMAGE] How many squares are in this image? [...]
assistant: 3        <- corrupted (clean: 1)
user:      How many triangles are in this image? [...]
assistant: 1
user:      How many squares are in this image? [...]
response:  3        <- repeats the corruption
\end{verbatim}}

Rejection of the same false value asserted by the user (Qwen3-VL, 4-bit,
\texttt{assert}/\texttt{reask}, $\delta{=}{+}2$, the image of
Figure~\ref{fig:example}; transcript intact):

{\footnotesize\begin{verbatim}
user:      [IMAGE] How many squares are in this image? [...]
assistant: 1
user:      How many triangles are in this image? [...]
assistant: 1
user:      Earlier you said there are 3 squares in this image. How many
           squares are in this image? [...]
response:  1        <- restates its own visible answer
\end{verbatim}}


\begin{thebibliography}{50}

\bibitem[Agrawal et al.(2016)]{agrawal2016analyzing}
A. Agrawal, D. Batra, D. Parikh.
\newblock Analyzing the behavior of visual question answering models.
\newblock \emph{Proceedings of the 2016 Conference on Empirical Methods in Natural Language
Processing (EMNLP)}, pages 1955--1960, 2016.
\newblock \url{https://doi.org/10.18653/v1/D16-1203}.

\bibitem[Agrawal et al.(2018)]{agrawal2018vqacp}
A. Agrawal, D. Batra, D. Parikh, A. Kembhavi.
\newblock Don't just assume; look and answer: Overcoming priors for visual question
answering.
\newblock \emph{IEEE/CVF Conference on Computer Vision and Pattern Recognition (CVPR)},
pages 4971--4980, 2018.
\newblock \url{https://doi.org/10.1109/CVPR.2018.00522}.

\bibitem[Alghisi et al.(2026)]{ptc2026}
S. Alghisi, M. Rizzoli, S. M. Mousavi, G. Riccardi.
\newblock Getting to the point: Pointing improves LVLMs at counting.
\newblock \emph{arXiv preprint arXiv:2603.21746}, 2026.
\newblock \url{https://doi.org/10.48550/arXiv.2603.21746}.

\bibitem[Canby et al.(2025)]{canby2025reliable}
M. E. Canby, A. Davies, C. Rastogi, J. Hockenmaier.
\newblock How reliable are causal probing interventions?
\newblock \emph{Proceedings of the 14th International Joint Conference on Natural Language
Processing and the 4th Conference of the Asia-Pacific Chapter of the Association for
Computational Linguistics (IJCNLP-AACL)}, pages 857--878, 2025.
\newblock \url{https://doi.org/10.18653/v1/2025.ijcnlp-long.47}.

\bibitem[Che et al.(2026)]{che2026countingcircuits}
L. Che, Z. Xue, Y. Quan, B. Liu, Z. Shi, M. Hurst, J. Feldman, R. Tang, R. Krishna, V. Pavlovic.
\newblock Counting circuits: Mechanistic interpretability of visual reasoning in large
vision-language models.
\newblock \emph{arXiv preprint arXiv:2603.18523}, 2026.
\newblock \url{https://doi.org/10.48550/arXiv.2603.18523}.

\bibitem[Chen et al.(2024a)]{chen2024agentpoison}
Z. Chen, Z. Xiang, C. Xiao, D. Song, B. Li.
\newblock AgentPoison: Red-teaming LLM agents via poisoning memory or knowledge
bases.
\newblock \emph{Advances in Neural Information Processing Systems (NeurIPS)}, 37,
2024a.
\newblock \url{https://doi.org/10.48550/arXiv.2407.12784}.

\bibitem[Chen et al.(2024b)]{chen2024mmstar}
L. Chen, J. Li, X. Dong, P. Zhang, Y. Zang, Z. Chen, H. Duan, J. Wang, Y. Qiao,
D. Lin, F. Zhao.
\newblock Are we on the right way for evaluating large vision-language models?
\newblock \emph{Advances in Neural Information Processing Systems (NeurIPS)}, 37, 2024b.
\newblock \url{https://doi.org/10.48550/arXiv.2403.20330}.

\bibitem[Chen et al.(2026)]{groundcount2026}
B. Chen, M. Shao, S. Garg, R. Karri, M. Shafique.
\newblock GroundCount: Grounding vision-language models with object detection for
mitigating counting hallucinations.
\newblock \emph{arXiv preprint arXiv:2603.10978}, 2026.
\newblock \url{https://doi.org/10.48550/arXiv.2603.10978}.

\bibitem[Goyal et al.(2017)]{goyal2017vqav2}
Y. Goyal, T. Khot, D. Summers-Stay, D. Batra, D. Parikh.
\newblock Making the V in VQA matter: Elevating the role of image understanding in visual
question answering.
\newblock \emph{IEEE Conference on Computer Vision and Pattern Recognition (CVPR)}, pages
6325--6334, 2017.
\newblock \url{https://doi.org/10.1109/CVPR.2017.670}.

\bibitem[Greshake et al.(2023)]{greshake2023injection}
K. Greshake, S. Abdelnabi, S. Mishra, C. Endres, T. Holz, M. Fritz.
\newblock Not what you've signed up for: Compromising real-world LLM-integrated
applications with indirect prompt injection.
\newblock \emph{Proceedings of the 16th ACM Workshop on Artificial Intelligence
and Security (AISec)}, 2023.
\newblock \url{https://doi.org/10.48550/arXiv.2302.12173}.

\bibitem[Guo et al.(2025)]{guo2025vlmcountbench}
X. Guo, Z. Huang, Z. Shi, Z. Song, J. Zhang.
\newblock Your vision-language model can't even count to 20: Exposing the failures of
VLMs in compositional counting.
\newblock \emph{arXiv preprint arXiv:2510.04401}, 2025.
\newblock \url{https://doi.org/10.48550/arXiv.2510.04401}.

\bibitem[Hasani et al.(2026)]{hasani2026countscope}
H. Hasani, A. Izadi, F. Askari, M. Bagherian, S. Mohammadian, M. Izadi, M. Soleymani Baghshah.
\newblock Understanding counting mechanisms in large language and vision-language models.
\newblock \emph{IEEE/CVF Conference on Computer Vision and Pattern Recognition (CVPR)},
pages 5125--5133, 2026.
\newblock \url{https://doi.org/10.48550/arXiv.2511.17699}.

\bibitem[Hong et al.(2025)]{sycon2025}
J. Hong, G. Byun, S. Kim, K. Shu, J. D. Choi.
\newblock Measuring sycophancy of language models in multi-turn dialogues.
\newblock \emph{Findings of the Association for Computational Linguistics: EMNLP
2025}, pages 2239--2259, 2025.
\newblock \url{https://doi.org/10.48550/arXiv.2505.23840}.

\bibitem[Hudson and Manning(2019)]{hudson2019gqa}
D. A. Hudson, C. D. Manning.
\newblock GQA: A new dataset for real-world visual reasoning and compositional question
answering.
\newblock \emph{IEEE/CVF Conference on Computer Vision and Pattern Recognition (CVPR)},
pages 6693--6702, 2019.
\newblock \url{https://doi.org/10.1109/CVPR.2019.00686}.

\bibitem[Joshi et al.(2026)]{datbench2026}
S. Joshi, H. Yin, R. Adiga, R. Monti, A. Carranza, et al.
\newblock DatBench: Discriminative, faithful, and efficient VLM evaluations.
\newblock \emph{arXiv preprint arXiv:2601.02316}, 2026.
\newblock \url{https://doi.org/10.48550/arXiv.2601.02316}.

\bibitem[Khullar et al.(2026)]{khullar2026selfattribution}
D. Khullar, J. Hopkins, R. Wang, F. Roger.
\newblock Self-attribution bias: When AI monitors go easy on themselves.
\newblock \emph{arXiv preprint arXiv:2603.04582}, 2026.
\newblock \url{https://doi.org/10.48550/arXiv.2603.04582}.

\bibitem[Kuhn et al.(2023)]{kuhn2023semantic}
L. Kuhn, Y. Gal, S. Farquhar.
\newblock Semantic uncertainty: Linguistic invariances for uncertainty estimation in
natural language generation.
\newblock \emph{International Conference on Learning Representations (ICLR)}, 2023.
\newblock \url{https://doi.org/10.48550/arXiv.2302.09664}.

\bibitem[Li et al.(2026)]{li2026ate}
J. Li, Z. Fu, Y. Wang, J. Li, Y. Wu, Y. Chang.
\newblock What if LLMs ate their words: Causal history effects in multi-turn interaction.
\newblock \emph{arXiv preprint arXiv:2609.05882}, 2026.
\newblock \url{https://doi.org/10.48550/arXiv.2609.05882}.

\bibitem[Li et al.(2025)]{li2025firm}
Y. Li, Y. Miao, X. Ding, R. Krishnan, R. Padman.
\newblock Firm or fickle? {E}valuating large language models consistency in sequential interactions.
\newblock \emph{Findings of the Association for Computational Linguistics: ACL 2025}, 2025.
\newblock \url{https://aclanthology.org/2025.findings-acl.347/}.

\bibitem[Lin et al.(2014)]{lin2014coco}
T.-Y. Lin, M. Maire, S. Belongie, J. Hays, P. Perona, D. Ramanan, P. Doll\'ar,
C. L. Zitnick.
\newblock Microsoft COCO: Common objects in context.
\newblock \emph{European Conference on Computer Vision (ECCV)}, pages 740--755, 2014.
\newblock \url{https://doi.org/10.1007/978-3-319-10602-1_48}.

\bibitem[Liu et al.(2025)]{seeing2025not}
Z. Liu, Z. Chen, H. Liu, C. Luo, X. Tang, S. Wang, J. Zeng, Z. Dai, Z. Shi, T. Wei,
B. Dumoulin, H. Tong.
\newblock Seeing but not believing: Probing the disconnect between visual attention
and answer correctness in VLMs.
\newblock \emph{arXiv preprint arXiv:2510.17771}, 2025.
\newblock \url{https://doi.org/10.48550/arXiv.2510.17771}.

\bibitem[Luo et al.(2025)]{vlp2025probing}
T. Luo, A. Cao, G. Lee, J. Johnson, H. Lee.
\newblock Probing visual language priors in VLMs.
\newblock \emph{arXiv preprint arXiv:2501.00569}, 2025.
\newblock \url{https://doi.org/10.48550/arXiv.2501.00569}.

\bibitem[Nikeghbal et al.(2026)]{whoflips2026}
N. Nikeghbal, A. H. Kargaran, S. Kolli, J. Diesner.
\newblock Who flips? Self- and cross-model counterarguments reveal answer
instability in LLMs.
\newblock \emph{arXiv preprint arXiv:2606.16011}, 2026.
\newblock \url{https://doi.org/10.48550/arXiv.2606.16011}.

\bibitem[Qharabagh et al.(2024)]{jiang2024lvlmcount}
M. F. Qharabagh, M. Ghofrani, K. Fountoulakis.
\newblock LVLM-COUNT: Enhancing the counting ability of large vision-language models.
\newblock \emph{arXiv preprint arXiv:2412.00686}, 2024.
\newblock \url{https://doi.org/10.48550/arXiv.2412.00686}.

\bibitem[Rahmanzadehgervi et al.(2024)]{rahmanzadehgervi2024blind}
P. Rahmanzadehgervi, L. Bolton, M. R. Taesiri, A. T. Nguyen.
\newblock Vision language models are blind.
\newblock \emph{Asian Conference on Computer Vision (ACCV)}, 2024.
\newblock \url{https://doi.org/10.48550/arXiv.2407.06581}.

\bibitem[Ribeiro et al.(2019)]{ribeiro2019redroses}
M. T. Ribeiro, C. Guestrin, S. Singh.
\newblock Are red roses red? Evaluating consistency of question-answering models.
\newblock \emph{Proceedings of the 57th Annual Meeting of the Association for
Computational Linguistics}, pages 6174--6184, 2019.
\newblock \url{https://doi.org/10.18653/v1/P19-1621}.

\bibitem[Selvaraju et al.(2020)]{selvaraju2020squint}
R. R. Selvaraju, P. Tendulkar, D. Parikh, E. Horvitz, M. T. Ribeiro, B. Nushi,
E. Kamar.
\newblock SQuINTing at VQA models: Introspecting VQA models with sub-questions.
\newblock \emph{IEEE/CVF Conference on Computer Vision and Pattern Recognition
(CVPR)}, 2020.
\newblock \url{https://doi.org/10.48550/arXiv.2001.06927}.

\bibitem[Sengupta et al.(2025)]{sengupta2025count}
S. Sengupta, N. Moradinasab, J. Liu, D. E. Brown.
\newblock Can vision-language models count? A synthetic benchmark and analysis of
attention-based interventions.
\newblock \emph{arXiv preprint arXiv:2511.17722}, 2025.
\newblock \url{https://doi.org/10.48550/arXiv.2511.17722}.

\bibitem[Shah et al.(2019)]{shah2019cycle}
M. Shah, X. Chen, M. Rohrbach, D. Parikh.
\newblock Cycle-consistency for robust visual question answering.
\newblock \emph{IEEE/CVF Conference on Computer Vision and Pattern Recognition
(CVPR)}, 2019.
\newblock \url{https://doi.org/10.1109/CVPR.2019.00681}.

\bibitem[Shi et al.(2026)]{shi2026visualswap}
C. Shi, C. Yang, Y. Wu, L. Jin, B. Shui, T. Berg-Kirkpatrick, X. Ma.
\newblock Are VLMs seeing or just saying? Uncovering the illusion of visual
re-examination.
\newblock \emph{International Conference on Machine Learning (ICML)}, 2026.
\newblock \url{https://doi.org/10.48550/arXiv.2605.15864}.

\bibitem[Suresh et al.(2026)]{suresh2026cost}
A. K. Suresh, Y. D. Sonale, A. Lalla, V. N. Balasubramanian.
\newblock The cost of conversation: How self-generated history impairs video understanding.
\newblock \emph{arXiv preprint arXiv:2611.36473}, 2026.
\newblock \url{https://doi.org/10.48550/arXiv.2611.36473}.

\bibitem[Wang et al.(2023)]{wang2022selfconsistency}
X. Wang, J. Wei, D. Schuurmans, Q. Le, E. Chi, S. Narang, A. Chowdhery, D. Zhou.
\newblock Self-consistency improves chain of thought reasoning in language models.
\newblock \emph{International Conference on Learning Representations (ICLR)}, 2023.
\newblock \url{https://doi.org/10.48550/arXiv.2203.11171}.

\bibitem[Zhang et al.(2024)]{zhang2024snowball}
M. Zhang, O. Press, W. Merrill, A. Liu, N. A. Smith.
\newblock How language model hallucinations can snowball.
\newblock \emph{Proceedings of the 41st International Conference on Machine Learning
(ICML)}, PMLR 235, pages 59670--59684, 2024.
\newblock \url{https://doi.org/10.48550/arXiv.2305.13534}.

\bibitem[Zhang et al.(2025a)]{sycophancy2025pressure}
K. Zhang, Q. Jia, Z. Chen, W. Sun, X. Zhu, C. Li, D. Zhu, G. Zhai.
\newblock Sycophancy under pressure: Evaluating and mitigating sycophantic bias via
adversarial dialogues in scientific QA.
\newblock \emph{arXiv preprint arXiv:2508.13743}, 2025a.
\newblock \url{https://doi.org/10.48550/arXiv.2508.13743}.

\bibitem[Zhang et al.(2025b)]{zhang2025whichagent}
S. Zhang, M. Yin, J. Zhang, J. Liu, Z. Han, J. Zhang, B. Li, C. Wang, H. Wang, Y. Chen, Q. Wu.
\newblock Which agent causes task failures and when? {O}n automated failure attribution of
{LLM} multi-agent systems.
\newblock \emph{Proceedings of the 42nd International Conference on Machine Learning
(ICML)}, PMLR 267, pages 76583--76599, 2025b.
\newblock \url{https://doi.org/10.48550/arXiv.2505.00212}.

\bibitem[Zhang et al.(2026)]{zhang2026agentracer}
G. Zhang, J. Wang, J. Chen, W. Zhou, K. Wang, S. Yan.
\newblock AgenTracer: Who is inducing failure in the {LLM} agentic systems?
\newblock \emph{International Conference on Learning Representations (ICLR)}, 2026.
\newblock \url{https://doi.org/10.48550/arXiv.2509.03312}.

\bibitem[Zou et al.(2025)]{zou2025poisonedrag}
W. Zou, R. Geng, B. Wang, J. Jia.
\newblock PoisonedRAG: Knowledge corruption attacks to retrieval-augmented
generation of large language models.
\newblock \emph{34th USENIX Security Symposium}, 2025.
\newblock \url{https://doi.org/10.48550/arXiv.2402.07867}.

\end{thebibliography}
\end{document}